\documentclass[twoside,11pt]{article}
\usepackage[utf8]{inputenc}
\usepackage{blindtext}

\usepackage{jmlr2e}
\usepackage{graphicx}%
\usepackage{multirow}%
\usepackage{amsmath,amssymb,amsfonts}%
\usepackage{mathrsfs}%
\usepackage[title]{appendix}%
\usepackage{xcolor}%
\usepackage{pifont}

\usepackage{textcomp}%
\usepackage{manyfoot}%
\usepackage{booktabs}%
\usepackage{algorithm}%
\usepackage{algorithmicx}%
\usepackage{algpseudocode}%
\usepackage{subcaption}
\usepackage{placeins}
\usepackage{listings}%
\usepackage{graphicx}
\usepackage{subcaption}
\usepackage{xcolor}
\definecolor{radeobg}{RGB}{232,240,250}
\definecolor{errorgreen}{RGB}{70,130,80}
\definecolor{radeobg}{HTML}{E4F2F3}   
\definecolor{avgbg}{HTML}{F4F3F0}     
\usepackage{colortbl}
\usepackage{longtable}
\usepackage{hyperref}
\hypersetup{
    colorlinks=true,
    linkcolor=cyan,
    citecolor=cyan,
    urlcolor=cyan
}
\usepackage[T1]{fontenc}
\lstdefinestyle{pystyle}{
  language=Python,
  basicstyle=\footnotesize\ttfamily,
  numbers=left,
  numberstyle=\tiny\color{gray},
  numbersep=8pt,
  frame=single,
  framesep=6pt,
  rulecolor=\color{gray!40},
  backgroundcolor=\color{gray!4},
  breaklines=true,
  tabsize=4,
  showstringspaces=false,
  keywordstyle=\color{blue!70!black}\bfseries,
  commentstyle=\color{green!45!black}\itshape,
  stringstyle=\color{red!60!black},
  emph={self},
  emphstyle=\color{purple!70!black},
}

\usepackage{lastpage}
\jmlrheading{23}{2022}{1-\pageref{LastPage}}{1/21; Revised 5/22}{9/22}{21-0000}{Author One and Author Two}

\ShortHeadings{A Unified Self-supervised Foundation
Model Across Diverse Medical Imaging Modalities}{A Unified Self-supervised Foundation
Model Across Diverse Medical Imaging Modalities}
\firstpageno{1}

\begin{document}

\title{RADEO: A Unified Self-supervised Foundation
Model Across Diverse Medical Imaging Modalities}

\author{%
\makebox[\textwidth][c]{%
\begin{tabular}{@{}c@{}}
Anant~Mehta$^{1*}$ \quad
Vicente~Balmaseda$^{1*}$ \quad
Xiyuan~Wei$^{1*}$ \quad
Ryan~King$^2$ \\
Varsha~Goalla$^1$ \quad
Girish~Bathla$^3$ \quad
Sadeer~G.~Al-Kindi$^2$ \\
Kyle~J.~Myers$^4$ \quad
Tianbao~Yang$^{1,\dagger}$
\end{tabular}%
}%
}

\begingroup
\renewcommand{\thefootnote}{}
\footnotetext{%
$^{1}$Department of Computer Science \& Engineering,
Texas A\&M University, TX, USA.
\quad
$^{2}$Houston Methodist DeBakey Heart and Vascular Center,
TX, USA.
\quad
$^{3}$Mayo Clinic, Rochester, MN, USA.
\quad
$^{4}$Hagler Institute for Advanced Study,
Texas A\&M University, TX, USA.
\quad
$^{*}$ Equal contribution
\quad
$^{\dagger}$Correspondence to
\texttt{tianbao-yang@tamu.edu}.
}
\endgroup
\setcounter{footnote}{4}

\editor{}

\maketitle
\vspace*{-0.1in}
\begin{abstract}%
We introduce {\bf RADEO}, a unified self-supervised foundation model designed to learn generalizable representations across diverse medical imaging modalities. RADEO is pretrained on a curated dataset of about 60 million 2D medical images spanning 14 imaging categories organized into 10 broad imaging families, without using any form of external supervision. To advance toward general-purpose medical imaging intelligence, we develop a unified architecture with two key components: (1) a shared network backbone that learns representations across all imaging modalities, and (2) a modality-aware conditioning pathway that accommodates heterogeneity. We comprehensively evaluate RADEO across 46 downstream tasks using 20 public datasets and 3 private datasets for external evaluation. With only 98 million total parameters, RADEO achieves strong and consistent performance across diverse tasks, attaining the best average rank among competing vision-only and vision-language foundation models (cf. Fig.~\ref{fig:rank_class}) . These results demonstrate the potential of unified self-supervised learning to develop generalizable foundation models across heterogeneous medical imaging modalities.

\begin{figure}[H]
    \centering
        \begin{subfigure}[t]{0.49\linewidth}
        \centering
        \includegraphics[width=\linewidth]{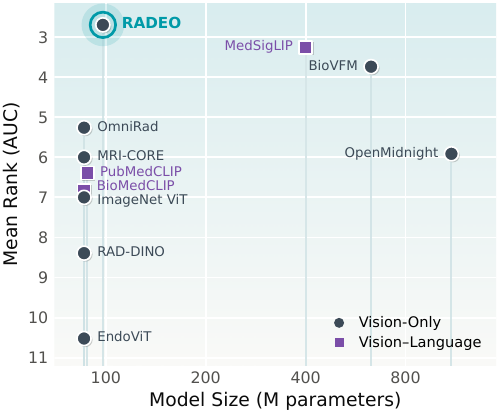}
        \caption{}
        \label{fig:rank_auc}
    \end{subfigure}
    \hfill
    \begin{subfigure}[t]{0.49\linewidth}
        \centering
        \includegraphics[width=\linewidth]{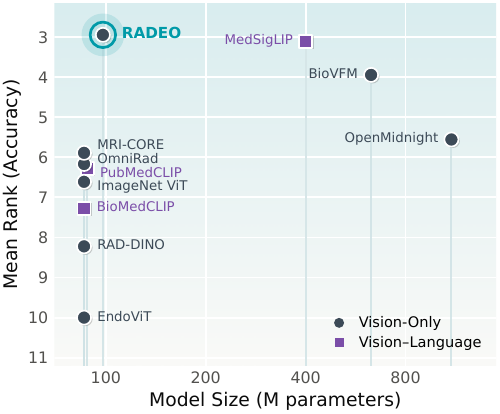}
        \caption{}
        \label{fig:rank_acc}
    \end{subfigure}

    \caption{Ranking of different medical foundation models across 23 datasets on 46 tasks.}
    \label{fig:rank_class}
\end{figure}
\end{abstract}


\newpage

\section{Introduction}\label{sec1}

Artificial intelligence is undergoing a fundamental shift from models built for individual tasks to foundation models that acquire broadly reusable capabilities through large-scale self-supervised pretraining. Large language models (LLMs) exemplify this transition: a single pretrained model can support diverse applications, from summarization and question answering to code generation and mathematical reasoning, without requiring a separate model to be trained from scratch for each task \citep{bommasani2021opportunities,brown2020language}. Their success motivates a broader ambition for medical imaging: to develop a common foundation for interpreting images across diseases, anatomical regions, and imaging modalities~\citep{liu2025biovfm,khan2025comprehensive}. Progress toward such general-purpose medical imaging intelligence requires a {\it visual encoder} that learns transferable representations for a broad range of downstream tasks across diverse imaging modalities.

Medical imaging presents both a compelling opportunity and a distinctive challenge for this transition. Radiological, optical, ophthalmic, sonographic, and cellular imaging capture complementary aspects of human anatomy and pathology, generating a rich and heterogeneous source of visual information. Yet much of medical imaging AI remains organized around individual tasks or imaging domains. Even foundation models are often pretrained within a single modality or specialty, such as chest X-ray, MRI, or pathology~\citep{perez2025exploring,dong2025mri,kaplan2025train}. These models can be highly effective within their intended domains, but they leave open whether a shared visual encoder can support the broader medical imaging landscape. Training separate models for individual modalities also limits the transfer of knowledge from one modality to another. These limitations motivate a unified model that learns jointly from large-scale data across diverse imaging modalities, enabling knowledge sharing across modalities and transfer to a broad range of downstream tasks.

\begin{figure}[t]
    \centering
    \begin{subfigure}[t]{0.70\linewidth}
        \centering
        \includegraphics[width=\linewidth]{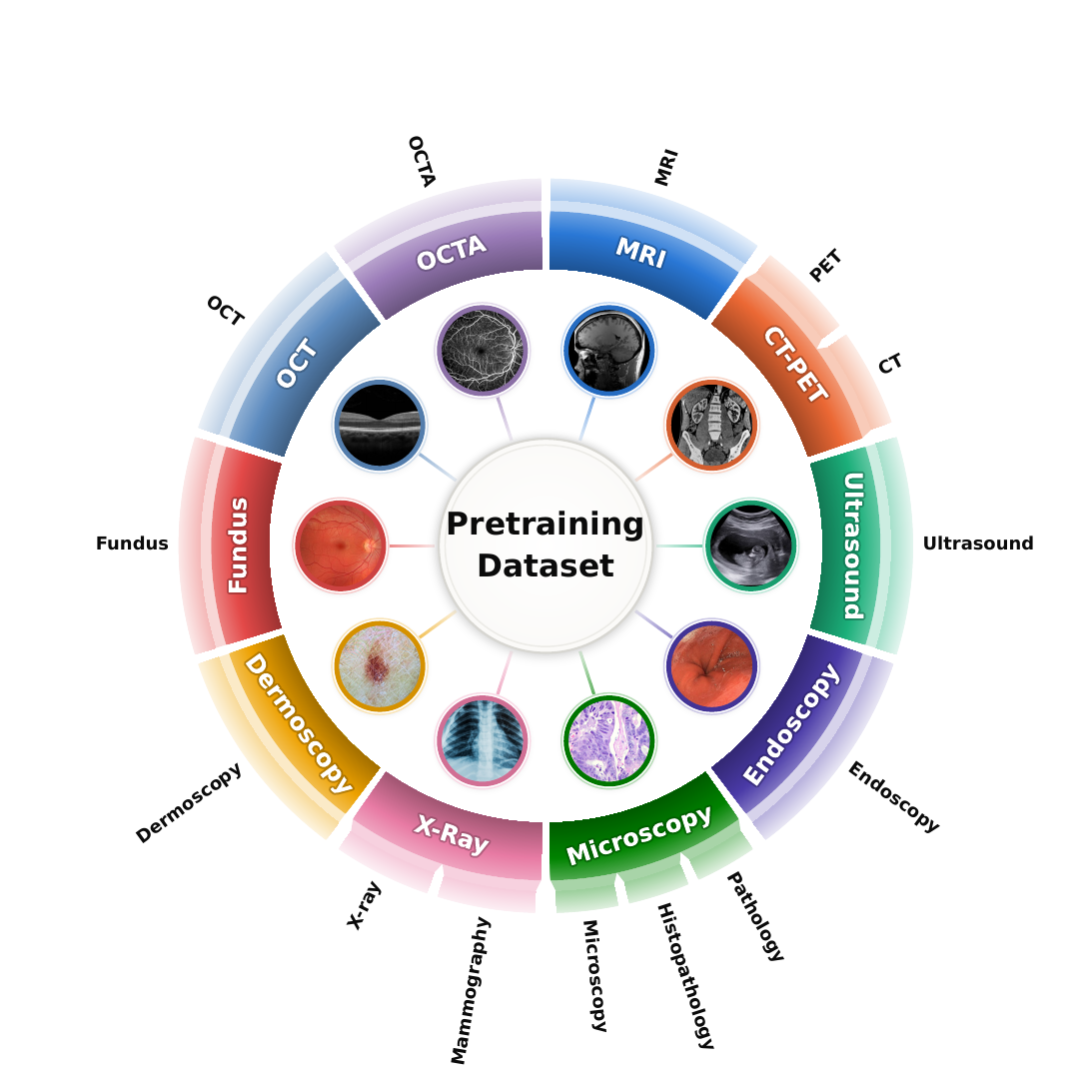}
        \caption{}
        \label{fig:modality_mapping}
    \end{subfigure}
    \vspace{0.5em}
    \begin{subfigure}[t]{0.70\linewidth}
        \centering
        \includegraphics[width=\linewidth]{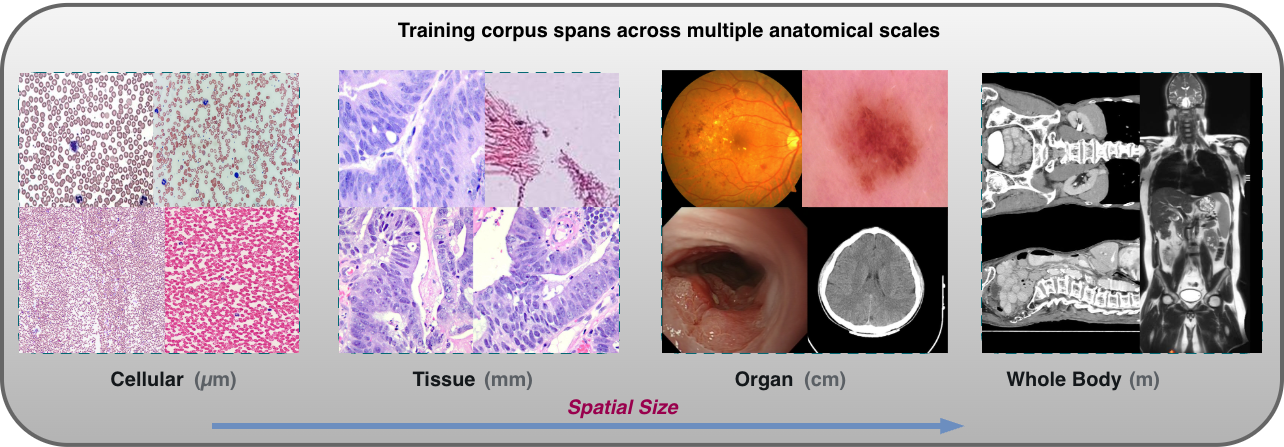}
        \caption{}
        \label{fig:radeonet-span}
    \end{subfigure}
    \caption{\textbf{Pretraining corpus composition and coverage.} \textbf{(a)} Mapping of 14 imaging categories across 10 major modality families in the 60 million pretraining dataset. \textbf{(b)} Representative samples spanning cellular, tissue, organ, and full-body scales.}
    \label{fig:radeo_coverage}
\end{figure}

A central design choice is the source of supervision used to build this foundation. Vision--language models learn from paired medical images and accompanying text, such as clinical reports that describe anatomical structures and diagnostic findings~\citep{wang2022medclip,zhang2023biomedclip,sellergren2025medgemma}. This approach provides valuable semantic supervision and supports language-based interactions. However, scaling paired medical image--text data across diverse modalities is more difficult than scaling image data alone. Clinical reports are produced within particular workflows, may describe an entire examination rather than individual images, and are not consistently available across imaging modalities or public datasets. Requiring paired text thus constrains which images can contribute to pretraining~\citep{perez2025exploring}. Vision-only self-supervised learning offers a complementary route: it derives its training signal directly from images, allowing pretraining to expand without a corresponding expansion in expert annotations or aligned clinical text.  This flexibility makes vision-only self-supervised learning a promising approach to building a general-purpose medical imaging foundation model from large-scale data across diverse modalities.

Removing the need for textual supervision, however, does not by itself resolve the challenge of learning across modalities. Medical images differ substantially in acquisition physics, spatial scale, appearance, and the biological structures they reveal. An encoder that transfers broadly must capture reusable visual structure while retaining distinctions that are meaningful within each modality. A straightforward approach is to pool images from different modalities and train a shared encoder through self-supervised learning~\citep{liu2025biovfm,sellergren2025medgemma}. This approach, however, leaves open a central question: 

\textbf{\emph{Can explicitly accommodating modality differences improve generalization within each modality while retaining the benefits of cross-modality transfer?}} 

To address this question, we introduce \textbf{RADEO}, a unified self-supervised foundation model that combines a shared visual backbone with modality-aware conditioning to learn common visual structure while accommodating modality-specific characteristics. RADEO is pretrained using robust contrastive self-supervised learning on a curated corpus of 60 million 2D medical images spanning 14 imaging categories organized into 10 broad imaging families (Fig.~\ref{fig:radeo_coverage}) and covering more than 50 anatomical regions (Fig.~\ref{fig:anatomy}). The backbone learns representations jointly across the full collection, while the conditioning pathway provides modality context to accommodate differences among imaging domains. This design enables shared learning across modalities while using modality context to account for their distinct visual characteristics. 

We evaluate RADEO across diverse medical imaging tasks, encompassing both single-image and multi-instance classification, using 20 public and 3 private datasets. The private datasets serve as external evaluation benchmarks.  Our comparisons include modality specific vision-only foundation models, and vision-language foundation models trained with text supervision. Despite having only 98 million parameters (93 million active per modality), RADEO achieves the best average rank among the evaluated foundation models and competitive or superior performance relative to models with 4--11$\times$ more parameters. We further demonstrate the benefits of cross-modality transfer and modality-aware conditioning, along with improvements in downstream performance as pretraining data scale increases. Together, these results support large-scale, modality-aware visual self-supervision as a promising foundation for general-purpose medical imaging intelligence.

\paragraph{Contributions.}
Our study makes three main contributions:
\begin{itemize}
\item \textbf{A unified, modality-aware visual foundation.}
We introduce RADEO, which combines a shared backbone with modality-aware conditioning to learn transferable representations across heterogeneous medical imaging modalities using robust contrastive self-supervised learning.

\item \textbf{Broad evaluation against specialist and generalist models.}
We assess transfer across diverse downstream tasks and imaging domains, demonstrating consistent strong performance of RADEO  with 98 million parameters and without paired text or diagnostic labels during pretraining.

\item \textbf{Empirical insights into cross-modality transfer, conditioning, and data scaling.}
Through controlled experiments, we demonstrate the benefits of cross-modality transfer and modality-aware conditioning, and show that increasing pretraining data improves downstream performance across diverse tasks and modalities.

\end{itemize}

\section{Results}\label{sec:results}

\subsection{Pretraining Dataset}

\begin{figure}[t]
    \centering
    \begin{subfigure}[t]{0.85\linewidth}
        \centering
        \includegraphics[width=\linewidth]{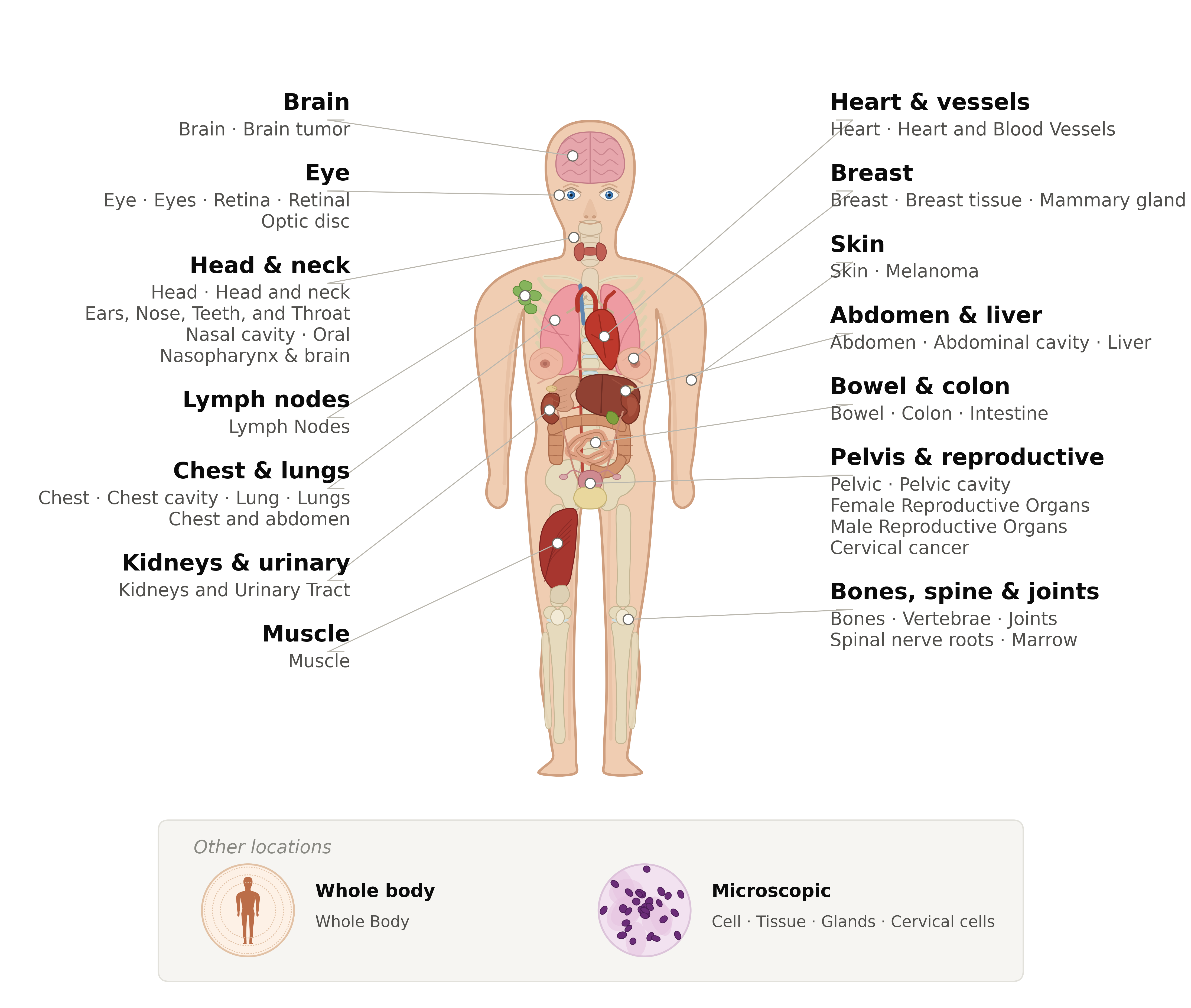}
        \caption{Pretraining data covers more than 50 anatomical regions.}
        \label{fig:anatomy}
    \end{subfigure}
        \vspace{0.5em}
    \begin{subfigure}[t]{0.85\linewidth}
        \centering
        \includegraphics[width=\linewidth]{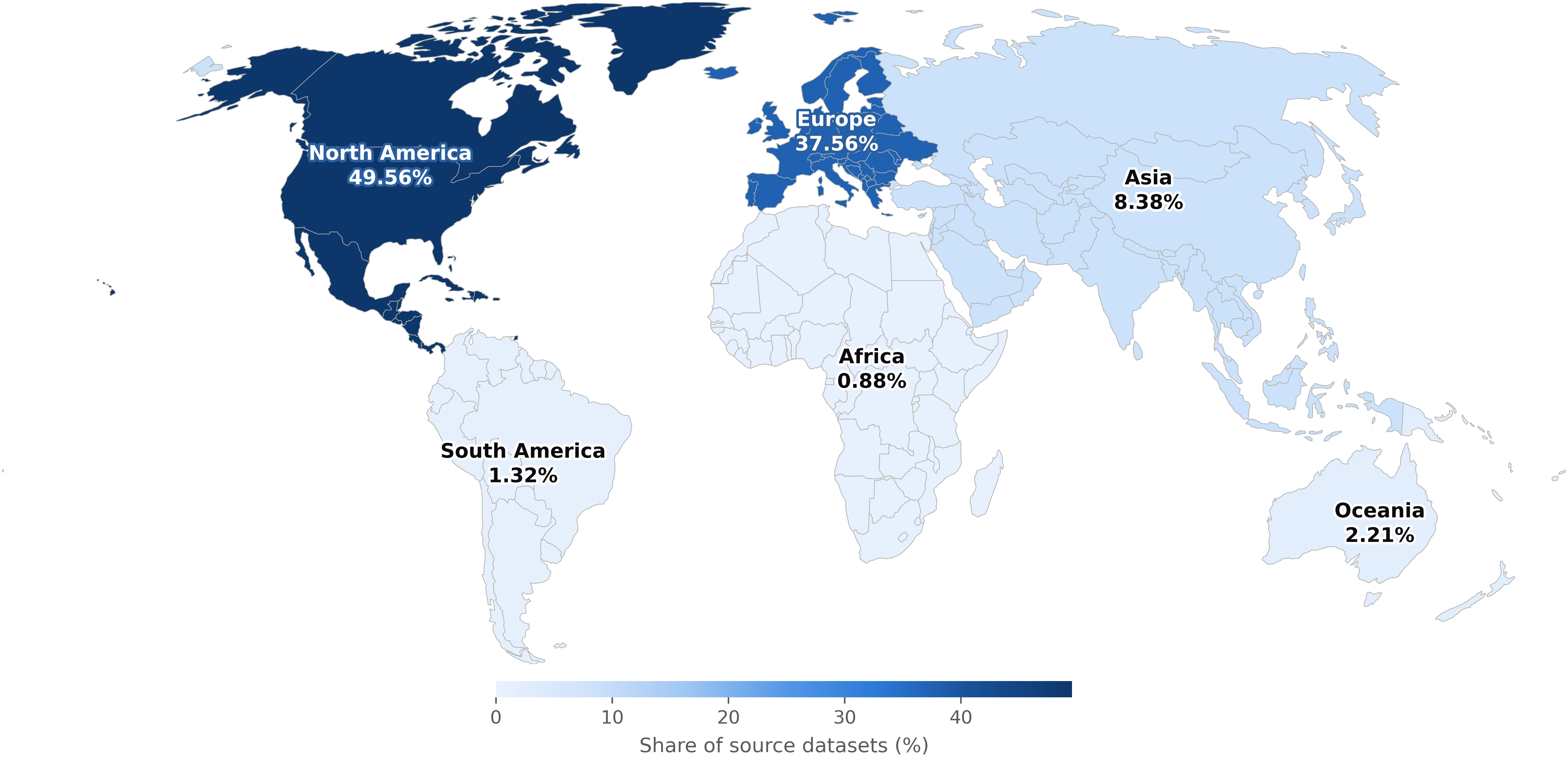}
        \caption{Distribution of the pretraining data across the globe.}
        \label{fig:world_map}
    \end{subfigure}

    \caption{Anatomical and geographic coverage of the pretraining dataset.}
\end{figure}

We assemble a large-scale pretraining corpus by curating and consolidating medical imaging datasets from online repositories and licensed platforms. As shown in Fig.~\ref{fig:radeo_coverage}, the source corpus spans 14 imaging modalities across cellular, tissue, organ, and whole-body scales, encompassing radiological (CT, PET, MRI, X-ray, and mammography), sonographic (ultrasound), optical (dermoscopy and endoscopy), ophthalmic (fundus, OCT, and OCTA), and microscopic and pathological (microscopy, histopathology, and pathology) imaging.  We consolidate the 14 modalities into 10 unified modality groups by grouping CT with PET, X-ray with mammography, and microscopy with histopathology and pathology, while retaining the remaining modalities as separate groups. These 10 groups define RADEO’s conditioning vocabulary as described in Section~\ref{sec:architecture}. This grouping accounts for shared visual characteristics among related modalities and limited data availability in others. For example, PET is grouped with CT given the limited availability of PET images in the corpus and the shared tomographic structure and overlapping anatomical coverage of these modalities. Hereafter, we describe the corpus using these 10 unified modality groups.

Anatomically, the corpus covers approximately nine broad body regions and more than 50 anatomical areas, including the brain, chest, abdomen, heart, skin, bone, retina, and reproductive organs (cf. Fig.~\ref{fig:anatomy}). The corpus also includes images spanning the entire body. Geographically, the source cohorts span North America, Europe, Asia, Africa, South America, and Oceania, with the largest representation from North America and Europe (cf. Fig.~\ref{fig:world_map}). This distribution reflects the availability of accessible medical imaging data rather than the global distribution of patients and diseases.

The collected raw data comprise 3D volumes, videos, and 2D images, with the 2D image count totaling 160 million. We apply several stages of sampling and filtering to construct a 60 million 2D image pretraining corpus, which is  described with more details in Section~\ref{sec:dataset-construction}. The final distribution across different modality groups are shown in Table~\ref{tab:curated-composition}.  CT-PET and MRI dominate the corpus, partly because these modalities are commonly acquired as 3D volumes from which we extract multiple 2D slices. In contrast, fundus, OCT, and OCTA contribute fewer images, reflecting their lower representation among the sources collected for this study. Overall, the corpus provides broad coverage across imaging modalities and anatomical scales, while retaining substantial imbalances in modality representation and geographic coverage.

\begin{table}[t] 
\centering
\small
\caption{Composition of the pretraining corpus after processing and filtering.}
\label{tab:curated-composition}
\begin{tabular}{l >{\columncolor{radeobg}}r r}
\toprule
Modality & Images Processed & Contribution (\%) \\
\midrule
MRI & 33,659,593 & 56.21 \\
CT-PET & 15,854,505 & 26.48 \\
Ultrasound & 3,470,223 & 5.79 \\
Endoscopy & 2,234,288 & 3.73 \\
Microscopy & 1,688,304 & 2.82 \\
X-Ray & 1,386,361 & 2.32 \\
Dermoscopy & 1,081,577 & 1.81 \\
Fundus & 321,895 & 0.54 \\
OCT & 183,695 & 0.31 \\
OCTA & 3,809 & 0.01 \\
\midrule
\rowcolor{avgbg}
\textbf{Total} & \textbf{59,884,250} & \textbf{100.00} \\
\bottomrule
\end{tabular}
\end{table}

\subsection{RADEO}
\label{sec:radeo_architecture}

\begin{figure}[t]
    \centering
    \includegraphics[width=0.99\linewidth]{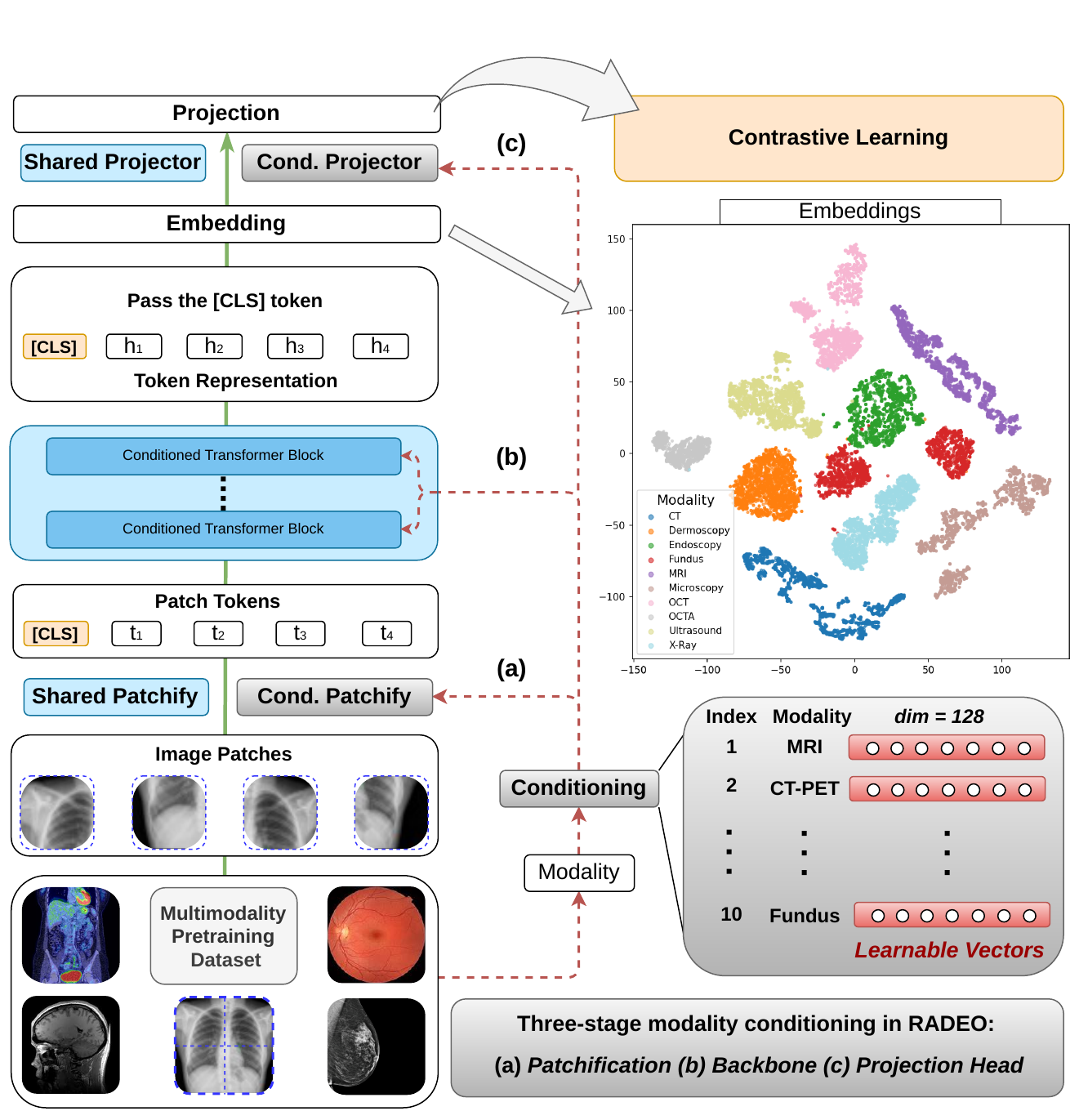}
    \caption{The RADEO architecture with modality conditioning at three stages: patchification, transformer blocks, and projection, to explicitly inform the model of the input image's modality.}
    \label{fig:radeo-arch}
\end{figure}

We now present RADEO, a unified medical imaging foundation model trained on the pretraining corpus described above. RADEO builds on a standard Vision Transformer (ViT) encoder~\citep{dosovitskiy2020image}, and introduces explicit modality conditioning into representation learning. We propose this architecture to leverage the diversity of heterogeneous medical imaging modalities and learn unified representations from medical images. Here, we describe the main architectural components; detailed formulations and implementation details are provided in Section~\ref{sec:architecture}. 

As illustrated in Fig.~\ref{fig:radeo-arch}, RADEO processes an input image through patchification, transformer blocks, and projection for contrastive learning. The image is first partitioned into patches and mapped to patch tokens. These patch tokens, together with a learnable \texttt{[CLS]} token, pass through a sequence of transformer blocks to produce contextualized token embeddings, with the final \texttt{[CLS]} token embedding serving as the image-level representation. A projection head then maps this representation into the embedding space used for contrastive learning.

To accommodate heterogeneous medical images, RADEO incorporates modality conditioning at three stages: \textit{patchification, transformer backbone, and projection}. During patchification, shared and modality-specific transformations jointly encode image patches, accommodating differences in low-level characteristics while retaining common visual patterns. Within the transformer backbone, modality identity modulates intermediate features through a conditioning mechanism inspired by Diffusion Transformers (DiTs)~\citep{peebles2023scalablediffusionmodelstransformers}. This mechanism uses a learned linear layer for each modality to adapt feature transformations within the shared encoder. Finally, the projection head incorporates modality information when mapping image-level representations into the contrastive embedding space. Together, these components enable modality-aware processing from input encoding to embeddings for contrastive learning  while preserving a shared visual backbone. 

\subsection{Performance across various Medical Modalities and Tasks}

We evaluate RADEO on downstream classification tasks by freezing the encoder and training linear classification heads.  We organize the evaluations into three complementary settings to assess RADEO across imaging modalities, task formulations, public and private datasets. First, we evaluate RADEO on 16 single-image classification tasks using public datasets that span diverse medical imaging modalities and include binary, multiclass, and multilabel classification (Section~\ref{sec:result-classification}). Second, we evaluate on four public datasets for multi-instance learning tasks to assess sample-level prediction by aggregating evidence across slices of 3D volumes or across patches that preserve fine spatial detail in large images (Section~\ref{sec:result-MIL}). Finally, we assess generalization on 26 classification tasks of three private datasets collected by an external organization, including 2 single-image classification datasets and one multi-instance learning dataset (Section~\ref{sec:result-external}).

For single-image classification, we train classification heads by minimizing the standard cross-entropy loss for each task and evaluate performance using accuracy and AUROC (AUC). For multi-instance classification, we train classification heads using the multi-instance deep AUC maximization (MIDAM) algorithm implemented in LibAUC library~\citep{DBLP:conf/icml/ZhuWCWSWY23,DBLP:conf/kdd/YuanZQLWY23} and evaluate performance using AUC only. Full evaluation details, including datasets, tasks, and metrics, are provided in Section~\ref{evaluation}.
\begin{table}[t]
\centering
\small
\setlength{\tabcolsep}{5pt}
\caption{Details of the medical foundation models for comparison. We report the
vision encoder backbone with its parameter count in millions (M), and whether
pretraining used a single imaging modality or several.}
\label{tab:model-sizes}
\begin{tabular}{lccc}
\toprule
Foundation Model & Vision Encoder & \#Params. & Imaging Modalities \\
\midrule
\rowcolor{avgbg}
\multicolumn{4}{c}{\textbf{Vision--Language}} \\
MedSigLIP~\citep{sellergren2025medgemma}
    & SigLIP-So400m/14 & 400M & Multi-Modality \\
PubMedCLIP~\citep{eslami2023pubmedclip}
    & ViT-B/32  & 88M  & Multi-Modality \\
BioMedCLIP~\citep{zhang2023biomedclip}
    & ViT-B/16  & 86M   & Multi-Modality \\
\rowcolor{avgbg}
\multicolumn{4}{c}{\textbf{Vision-Only}} \\
BioVFM~\citep{liu2025biovfm}
    & ViT-H/14 & 630M  & Multi-Modality \\
OmniRad~\citep{zedda2026omnirad}
    & ViT-B/14  & 86M   & Multi-Modality \\
OpenMidnight~\citep{kaplan2025train}
    & ViT-G/14  & 1100M & Microscopy \\
MRI-CORE~\citep{dong2025mri}
    & ViT-B/16  & 86M   & MRI \\
Rad-DINO~\citep{perez2025exploring}
    & ViT-B/14  & 86M   & X-Ray \\
EndoViT~\citep{batic2024endovit}
    & ViT-B/16  & 86M   & Endoscopy \\
IN-ViT~\citep{deng2009imagenet}
    & ViT-B/16  & 86M   & Natural Images \\
\rowcolor{radeobg}
\textbf{RADEO}
    & \textbf{ViT-B/16} & \textbf{98M} & \textbf{Multi-Modality} \\
\bottomrule
\end{tabular}
\end{table}
We compare RADEO with the baseline foundation models summarized in Table~\ref{tab:model-sizes}, using the same evaluation protocol described above. These baselines include vision--language and vision-only models of varying sizes, pretrained on single or multiple imaging modalities.

\subsubsection{Performance ranking across datasets}

To compare the overall performance across this diverse evaluation suite, we report mean rank of performance across datasets. Each dataset is weighted equally, capturing model consistency across tasks rather than isolated peak performance.   Figure~\ref{fig:rank_auc} shows mean ranks in terms of  AUC across all 23 datasets including public and private datasets. Figure~\ref{fig:rank_acc} plots that for top-1 classification accuracy across the 18 single-image benchmarks. Comprehensive results are available in Tables \ref{tab:app-acc-vlm}-\ref{tab:radeo-sheet-modality-acc} (Appendix \ref{app:results}).

RADEO ranks first overall in AUC with an average rank of $2.70$ on all datasets, ahead of MedSigLIP ($3.26$) and BioVFM ($3.74$).   Similarly,  RADEO achieves the best mean rank in accuracy. Single-modality foundation models, including OpenMidnight, EndoViT, Rad-DINO and MRI-CORE, generally rank lower across this diverse evaluation suite, suggesting that modality-specific pretraining may limit their transfer across imaging domains. 
In the following sections, we present detailed findings for each evaluation setting.

\subsubsection{Single-image classification on 16 public datasets}
\label{sec:result-classification}
\begin{figure}[t]
    \centering
    \begin{subfigure}[t]{0.82\linewidth}
        \centering
        \includegraphics[width=\linewidth]{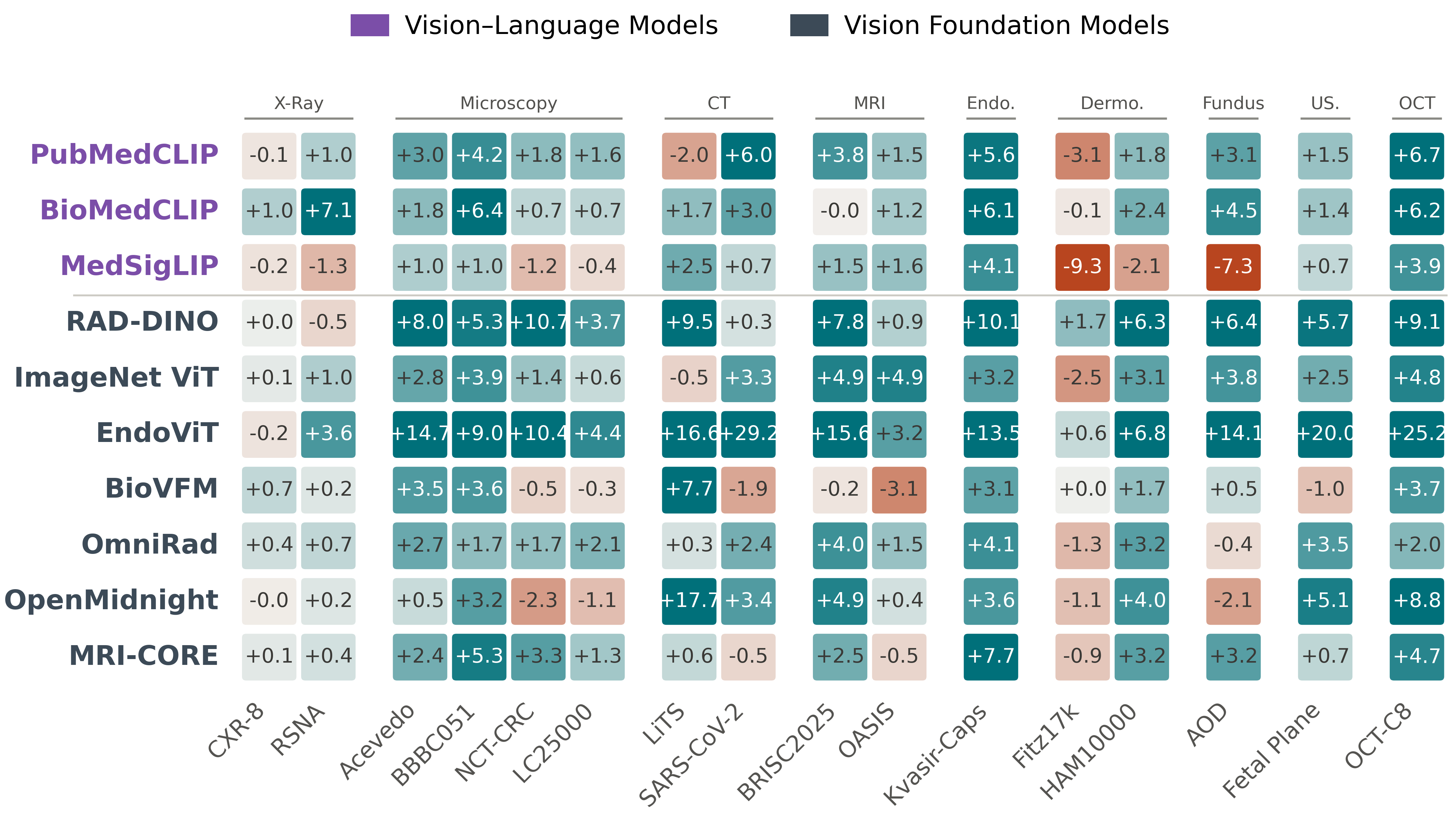}
        \caption{Accuracy}
        \label{fig:rank_acc-heatmap}
    \end{subfigure}

    \vspace{0.5em}

    \begin{subfigure}[t]{0.82\linewidth}
        \centering
        \includegraphics[width=\linewidth]{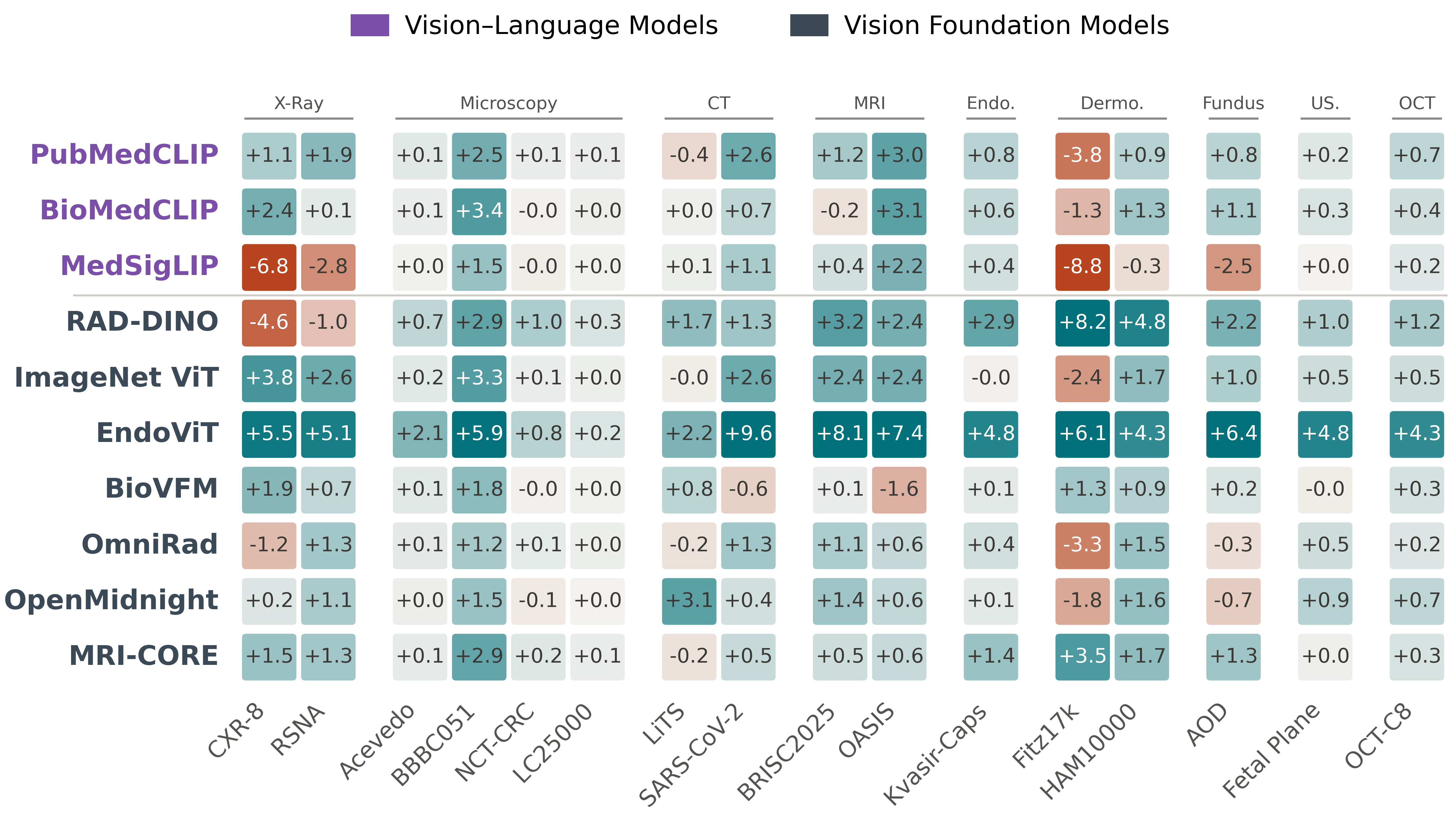}
        \caption{AUC}
        \label{fig:rank_auc-heatmap}
    \end{subfigure}

\caption{Performance differences between RADEO and state-of-the-art models across
various single-image public datasets. The heatmap shows the \textcolor{teal}{gain} or \textcolor{orange}{deficit} of RADEO relative to each baseline.}
\label{fig:main-result}
\end{figure}

We use the 16 public datasets listed in Table~\ref{tab:eval_datasets} (Appendix \ref{app:datasets}), which span diverse imaging modalities and include binary, multiclass, and multilabel classification tasks. The datasets used for these benchmarks may include images present in the pretraining corpus and therefore should not be considered independent external evaluations. However, no labels are used during pretraining, so these evaluations assess the utility of the learned representations for downstream classification across diverse imaging modalities.

Figure~\ref{fig:main-result} shows the per-dataset performance differences between RADEO and each baseline.  RADEO outperforms the baselines in 128 of 160 accuracy comparisons (80\%) and 130 of 160 AUC comparisons (81.2\%), with gains distributed across modalities rather than concentrated in a single domain. The color heatmap is predominantly \textcolor{teal}{teal} indicating that RADEO outperforms most baselines on most tasks, rather than winning a few datasets outright.

Table~\ref{tab:specialists} compares RADEO with each specialist model on its respective modality. RADEO achieves performance comparable to these modality-specific models, demonstrating that pretraining across multiple modalities can match specialist performance. These results further motivate the pursuit of general medical intelligence across imaging modalities.

 \begin{table}[t]
\centering
\caption{Specialist baselines evaluated on their respective modalities. Each row
compares RADEO against a model pretrained specifically for that domain:
Rad-DINO for X-ray, EndoViT for endoscopy, OpenMidnight for microscopy, and MRI-CORE for MRI.}
\label{tab:specialists}
\footnotesize
\begin{tabular}{@{}ll cc cc@{}}
\toprule
Modality & Dataset & \multicolumn{2}{c}{Accuracy (\%)} & \multicolumn{2}{c}{AUC (\%)} \\
\cmidrule(lr){3-4}\cmidrule(lr){5-6}
& & Specialist & \cellcolor{radeobg}RADEO & Specialist & \cellcolor{radeobg}RADEO \\
\midrule
\multirow{1}{*}{Endoscopy}
& Kvasir-Caps
  & $81.89_{\textcolor{errorgreen}{\scriptscriptstyle\pm 0.41}}$
  & \cellcolor{radeobg}$\mathbf{95.34}_{\textcolor{errorgreen}{\scriptscriptstyle\pm 0.36}}$
  & $94.45_{\textcolor{errorgreen}{\scriptscriptstyle\pm 0.36}}$
  & \cellcolor{radeobg}$\mathbf{99.27}_{\textcolor{errorgreen}{\scriptscriptstyle\pm 0.01}}$ \\
\midrule
\multirow{4}{*}{Microscopy}
& Acevedo
  & $97.19_{\textcolor{errorgreen}{\scriptscriptstyle\pm 0.30}}$
  & \cellcolor{radeobg}$\mathbf{97.72}_{\textcolor{errorgreen}{\scriptscriptstyle\pm 0.27}}$
  & $99.89_{\textcolor{errorgreen}{\scriptscriptstyle\pm 0.01}}$
  & \cellcolor{radeobg}$\mathbf{99.92}_{\textcolor{errorgreen}{\scriptscriptstyle\pm 0.01}}$ \\
& BBBC051
  & $56.43_{\textcolor{errorgreen}{\scriptscriptstyle\pm 1.38}}$
  & \cellcolor{radeobg}$\mathbf{59.68}_{\textcolor{errorgreen}{\scriptscriptstyle\pm 1.58}}$
  & $88.50_{\textcolor{errorgreen}{\scriptscriptstyle\pm 0.09}}$
  & \cellcolor{radeobg}$\mathbf{89.96}_{\textcolor{errorgreen}{\scriptscriptstyle\pm 0.14}}$ \\
& NCT-CRC
  & $\mathbf{99.27}_{\textcolor{errorgreen}{\scriptscriptstyle\pm 0.08}}$
  & \cellcolor{radeobg}$96.99_{\textcolor{errorgreen}{\scriptscriptstyle\pm 0.43}}$
  & $\mathbf{99.89}_{\textcolor{errorgreen}{\scriptscriptstyle\pm 0.01}}$
  & \cellcolor{radeobg}$99.79_{\textcolor{errorgreen}{\scriptscriptstyle\pm 0.01}}$ \\
& LC25000
  & $\mathbf{99.93}_{\textcolor{errorgreen}{\scriptscriptstyle\pm 0.05}}$
  & \cellcolor{radeobg}$98.80_{\textcolor{errorgreen}{\scriptscriptstyle\pm 0.59}}$
  & $\mathbf{100.00}_{\textcolor{errorgreen}{\scriptscriptstyle\pm 0.00}}$
  & \cellcolor{radeobg}$\mathbf{100.00}_{\textcolor{errorgreen}{\scriptscriptstyle\pm 0.00}}$ \\
\midrule
\multirow{2}{*}{MRI}
& Brisc2025
  & $77.71_{\textcolor{errorgreen}{\scriptscriptstyle\pm 1.55}}$
  & \cellcolor{radeobg}$\mathbf{80.20}_{\textcolor{errorgreen}{\scriptscriptstyle\pm 0.95}}$
  & $95.20_{\textcolor{errorgreen}{\scriptscriptstyle\pm 0.31}}$
  & \cellcolor{radeobg}$\mathbf{95.65}_{\textcolor{errorgreen}{\scriptscriptstyle\pm 0.43}}$ \\
& OASIS
  & $\mathbf{82.77}_{\textcolor{errorgreen}{\scriptscriptstyle\pm 0.08}}$
  & \cellcolor{radeobg}$82.29_{\textcolor{errorgreen}{\scriptscriptstyle\pm 2.47}}$
  & $93.84_{\textcolor{errorgreen}{\scriptscriptstyle\pm 0.20}}$
  & \cellcolor{radeobg}$\mathbf{94.40}_{\textcolor{errorgreen}{\scriptscriptstyle\pm 0.14}}$ \\
\midrule
\multirow{2}{*}{X-Ray}
& Chest X-ray8
  & $94.51_{\textcolor{errorgreen}{\scriptscriptstyle\pm 0.07}}$
  & \cellcolor{radeobg}$\mathbf{94.55}_{\textcolor{errorgreen}{\scriptscriptstyle\pm 0.06}}$
  & $\mathbf{79.97}_{\textcolor{errorgreen}{\scriptscriptstyle\pm 0.05}}$
  & \cellcolor{radeobg}$75.39_{\textcolor{errorgreen}{\scriptscriptstyle\pm 0.60}}$ \\
& RSNA
  & $\mathbf{83.31}_{\textcolor{errorgreen}{\scriptscriptstyle\pm 0.20}}$
  & \cellcolor{radeobg}$82.84_{\textcolor{errorgreen}{\scriptscriptstyle\pm 0.12}}$
  & $\mathbf{87.51}_{\textcolor{errorgreen}{\scriptscriptstyle\pm 0.30}}$
  & \cellcolor{radeobg}$86.48_{\textcolor{errorgreen}{\scriptscriptstyle\pm 0.45}}$ \\
\bottomrule
\end{tabular}
\end{table}

Finally, RADEO remains competitive in average performance with substantially larger models while using a 98M-parameter encoder, approximately 4--11$\times$ smaller than several leading baselines. Across the 16 single-image classification tasks, RADEO achieves a mean accuracy of 84.95\%, comparable to MedSigLIP (85.24\%), the 400M-parameter vision encoder used in Google's MedGemma, and higher than BioVFM (83.84\%; 630M parameters) and OpenMidnight (82.12\%; 1.1B parameters). RADEO also achieves a mean AUC of 94.22\%, compared with 95.18\% for MedSigLIP and 93.84\% for BioVFM.
MedSigLIP’s advantages are quite pronounced in dermoscopy and fundus imaging, where its use of label-based supervision for these modalities during pretraining may be particularly beneficial, given the limited representation of these modalities in the pretraining corpus. However, RADEO outperforms MedSigLIP on the private fundus dataset, achieving an average AUC of 94.60\% across 7 tasks compared with 91.10\%, a gain of 3.5 percentage points (Tables~\ref{tab:med-embed-fundus-a} and~\ref{tab:med-embed-fundus-b}, Appendix \ref{app:results}), suggesting that its representations, learned through self-supervision without labels, transfer effectively under possible distribution shift.

\subsubsection{Multi-instance classification on four public datasets}
\label{sec:result-MIL}
Many medical diagnoses require integrating information across multiple images or image patches. For example, a tumour may be visible in only a few axial slices of a 3D MRI or CT scan. Similarly, a high-resolution whole-slide image (WSI) may contain thousands of patches, only some of which contain diagnostically relevant tissue. Multiple-instance learning (MIL) addresses this setting by treating each sample as a \emph{bag} of instances and predicting one label per bag. Each instance is encoded independently, and a pooling module aggregates the instance features into a study-level representation (cf. Fig.~\ref{fig:mil-train}, Appendix \ref{app:datasets}). We evaluate this setting on four public benchmarks spanning microscopy, MRI, and CT, as summarized in Table~\ref{tab:mil_datasets} (Appendix \ref{app:datasets}).

\begin{figure}[t]
    \centering
    \begin{subfigure}{0.92\linewidth}
        \centering
        \includegraphics[width=\linewidth]{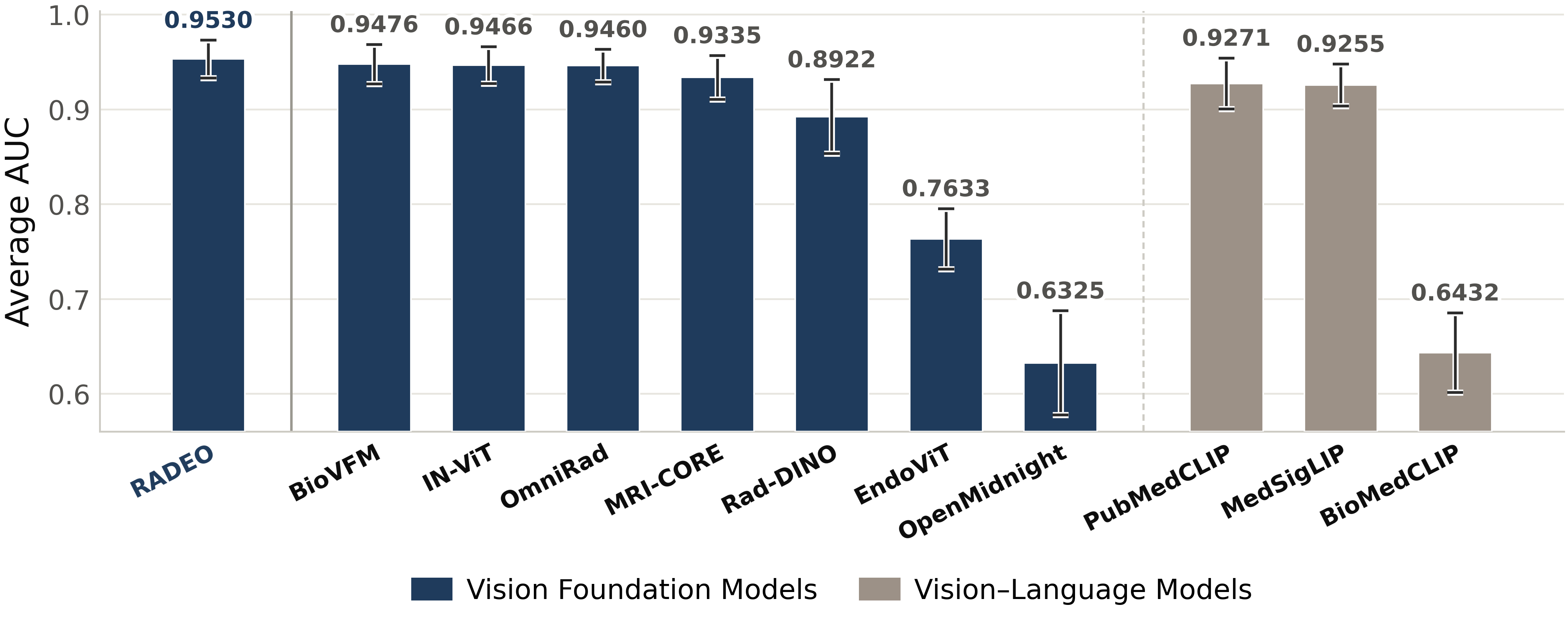}
        \phantomsubcaption
        \label{fig:Mil}
    \end{subfigure}

    \vspace{0.5em}

    \begin{subfigure}{\linewidth}
        \centering
        \includegraphics[width=\linewidth]{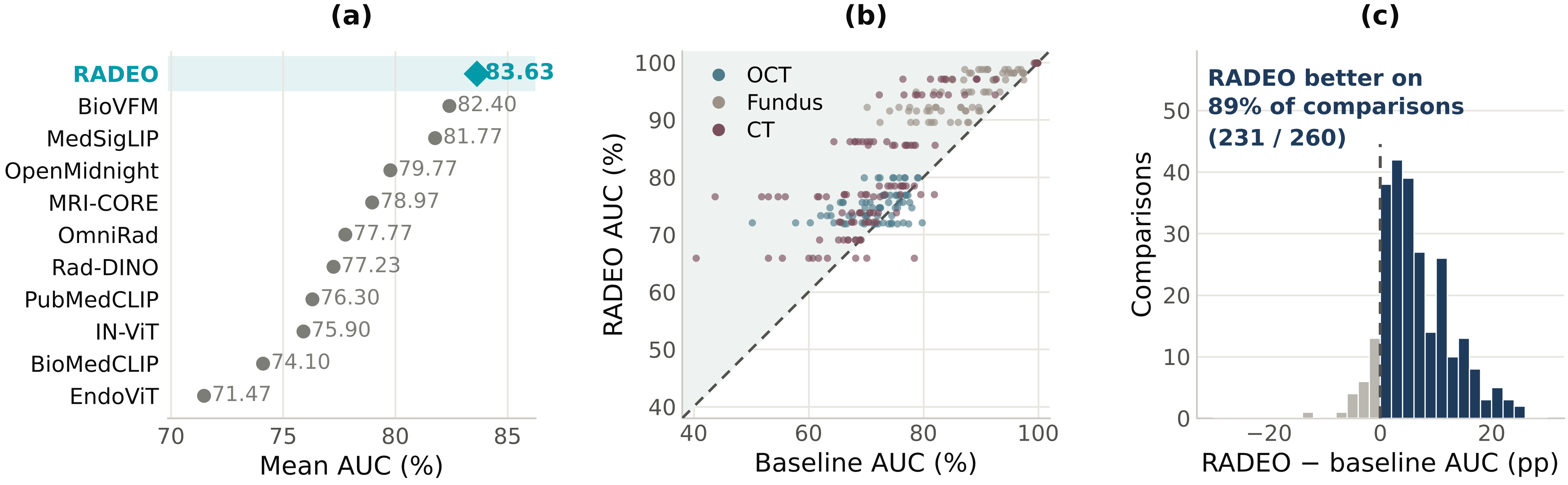}
        \phantomsubcaption
        \label{fig:External-avg}
    \end{subfigure}
    \caption{\textbf{Top:} Average AUC over four multi-instance learning
    benchmarks (mean $\pm$ s.d., across seeds). \textbf{Bottom:} External evaluation on three private datasets, including (a) average AUC on three datasetes, (b) RADEO versus every baseline over $260$ comparisons, and (c) the histogram of improvements of RADEO.
    }
    \label{fig:mil-external}
\end{figure}

The top panel of Fig.~\ref{fig:mil-external} plots the averaged AUC score on the four tasks, with per-dataset results reported in Table~\ref{tab:mil_auc} (Appendix \ref{app:results}). We can see that RADEO achieves the highest average AUC across the four benchmarks.  Notably, MedSigLIP, the strongest baseline on the standard single-instance tasks, falls substantially behind RADEO in the MIL setting. We hypothesize that this gap may be partly due to the limited availability of slice-level image–text pairs for 3D MRI and CT scans and patch-level pairs for whole-slide images, highlighting the potential benefit of visual-only pretraining when text supervision is scarce at the instance level.

\subsubsection{External evaluations on three private datasets}
\label{sec:result-external}
We evaluate RADEO on three external private datasets collected at Houston Methodist Hospital in Texas (United States), spanning CT for multi-instance classification, OCT and fundus imaging for single-image classification. Across the three datasets, we evaluate models on 26 tasks that involve detecting clinically important imaging findings, identifying ocular and systemic conditions, predicting incident clinical outcomes, and inferring demographic attributes from medical images. Dataset descriptions and the full task list are given in Appendix Table~\ref{tab:external_tasks}, with per-task results in Tables~\ref{tab:med-embed-nuclear_perfusion_ct-a}--\ref{tab:radeo-sheet-modality-acc} (Appendix \ref{app:results}).

The bottom panel of Fig.~\ref{fig:mil-external} compares RADEO with other models across the three external datasets. (a) shows that RADEO achieves the highest average AUC across the three external datasets at 83.63\%, compared with 82.40\% for BioVFM and 81.77\% for MedSigLIP. This advantage reflects RADEO's leading performance on Fundus and CT, despite lower OCT performance than these two baselines. (b) presents 260 task-level comparisons across 26 tasks and 10 competing models, with most points lying above the identity line, indicating higher AUCs for RADEO. In particular, RADEO outperforms the baselines in 231 out of 260 comparisons (89\%), including 110/120 on CT (Tables~\ref{tab:med-embed-nuclear_perfusion_ct-a}--\ref{tab:med-embed-nuclear_perfusion_ct-b}), 52/70 on OCT (Table~\ref{tab:med-embed-oct-a}--\ref{tab:med-embed-oct-b}), and 69/70 on Fundus (Table~\ref{tab:med-embed-fundus-a}--\ref{tab:med-embed-fundus-b}). (c) indicates that the distribution of AUC differences predominantly favors RADEO, with a mean gain of 6.34 percentage points and a median gain of 4.75 percentage points. 

Notably, RADEO substantially outperforms the baseline models on all five calcification tasks in the external CT dataset (task columns~2--6 of Table~\ref{tab:med-embed-nuclear_perfusion_ct-a}). These tasks involve detecting cardiovascular calcium deposits on CT scans. Three assess whether the coronary artery calcium (CAC) score meets clinically relevant thresholds ($>0$, $\geq 100$, and $\geq 400$), and the remaining two assess calcification of the thoracic aorta and aortic valve. CAC is a strong independent predictor of future cardiovascular events and is routinely used to guide preventive treatment decisions. At the three CAC thresholds, RADEO improves AUC by 3.6, 1.9, and 4.4 percentage points, respectively, over the strongest baseline for each task. For detecting aortic valve calcification on the index CT examination, RADEO outperforms the next-best model, MedSigLIP, by 12.6 percentage points in AUC (86.2\% vs.\ 73.6\%).

\subsection{Scaling, Conditioning and Cross-modality Transfer}
\label{sec:ablation}

\begin{figure}[H]
    \centering
    \includegraphics[width=0.90\linewidth]{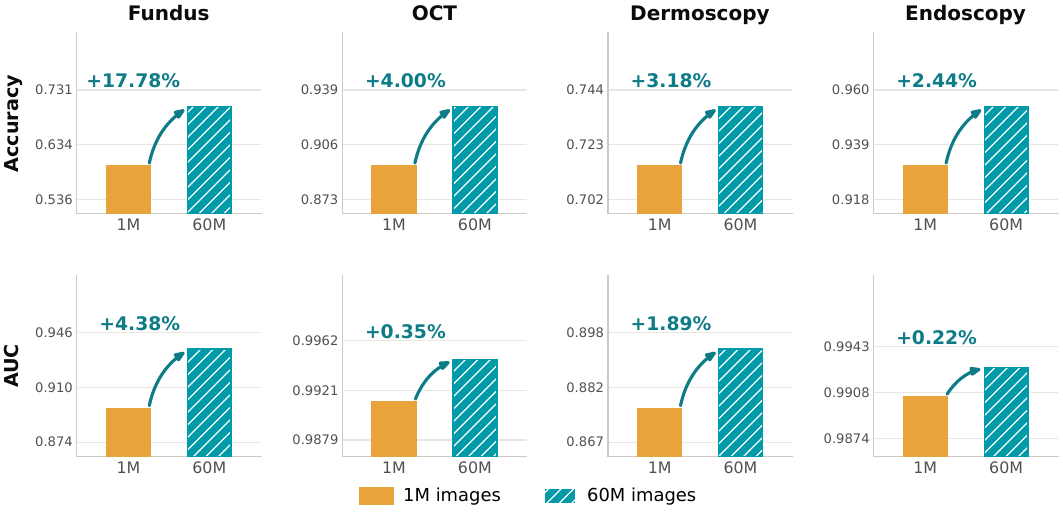}
    \caption{Benefits of scaling RADEO pretraining from 1M to 60M images. The percentage improvement numbers are calculated relative to the performance achieved using 1 million pretraining images.}
    \label{fig:scaling}
\end{figure}

\paragraph{Data scaling.} We evaluate RADEO at two pretraining scales: a randomly sampled 1M-image subset spanning all modalities and the full 60M-image corpus.

Scaling from 1M to 60M images improves mean accuracy from $83.26\%$ to $84.95\%$ and mean AUC from $93.50\%$ to $94.22\%$ as shown in Table~\ref{tab:scale-acc-auc} (Appendix \ref{app:data-scaling}). Gains are particularly pronounced for underrepresented modalities, with relative accuracy improvements of approximately $17.78\%$ for fundus, $4\%$ for OCT, and $3\%$ for dermoscopy as shown in Fig.~\ref{fig:scaling}. In contrast, MRI and CT show smaller gains. Together, they account for $82.7\%$ of the corpus and are already substantially represented in the 1M-image subset. This pattern suggests that scaling particularly benefits modalities that remain data-limited at smaller scales.


\begin{table}[t]
\centering
\small
\setlength{\tabcolsep}{8pt}
\caption{Effect of adding 200K modality-specific images to the 1M subset as evaluated on different public imaging datasets. \emph{Top-3 Avg.} is the average score across the three imaging datasets whose modalities are most closely related to the added modality, based on the column-wise similarities in Fig.~\ref{fig:matrix}. \emph{Overall Avg.} is computed across all 16 datasets.}
\label{tab:ablation-extra-modality}
\begin{tabular}{lccc}
\toprule
Modality & 1M  & 1.2M  & Rel. Imp. (\%) \\
\midrule
\multicolumn{4}{l}{\textit{+ 200K CT}} \\
\rowcolor{radeobg}\quad CT & 83.85 & 84.14 & \textcolor{green!50!black}{+0.35} \\
\quad MRI & 80.72 & 81.97 & \textcolor{green!50!black}{+1.55} \\
\quad OCT & 89.29 & 89.68 & \textcolor{green!50!black}{+0.44} \\
\cmidrule(lr){2-4}
\rowcolor{avgbg}\quad Top-3 Avg. & 84.62 & \textbf{85.26} & \textcolor{green!50!black}{+0.76} \\
\rowcolor{avgbg}\quad Overall Avg. & 83.26 & 83.45 & \textcolor{green!50!black}{+0.23} \\
\midrule
\multicolumn{4}{l}{\textit{+ 200K Fundus}} \\
\rowcolor{radeobg}\quad Fundus & 59.55 & 71.32 & \textcolor{green!50!black}{+19.76} \\
\quad Dermoscopy & 71.47 & 72.85 & \textcolor{green!50!black}{+1.93} \\
\quad Endoscopy & 93.07 & 93.31 & \textcolor{green!50!black}{+0.26} \\
\cmidrule(lr){2-4}
\rowcolor{avgbg}\quad Top-3 Avg. & 74.70 & \textbf{79.16} & \textcolor{green!50!black}{+5.97} \\
\rowcolor{avgbg}\quad Overall Avg. & 83.26 & 84.39 & \textcolor{green!50!black}{+1.36} \\
\midrule
\multicolumn{4}{l}{\textit{+ 200K X-Ray}} \\
\rowcolor{radeobg}\quad X-Ray & 88.69 & 88.70 & \textcolor{green!50!black}{+0.01} \\
\quad MRI & 80.72 & 81.09 & \textcolor{green!50!black}{+0.46} \\
\quad OCT & 89.29 & 89.48 & \textcolor{green!50!black}{+0.21} \\
\cmidrule(lr){2-4}
\rowcolor{avgbg}\quad Top-3 Avg. & 86.23 & \textbf{86.33} & \textcolor{green!50!black}{+0.12} \\
\rowcolor{avgbg}\quad Overall Avg. & 83.26 & 83.36 & \textcolor{green!50!black}{+0.12} \\
\midrule
\multicolumn{4}{l}{\textit{+ 200K Ultrasound}} \\
\rowcolor{radeobg}\quad Ultrasound & 91.64 & 91.80 & \textcolor{green!50!black}{+0.17} \\
\quad MRI & 80.72 & 81.30 & \textcolor{green!50!black}{+0.72} \\
\quad OCT & 89.29 & 89.33 & \textcolor{green!50!black}{+0.04} \\
\cmidrule(lr){2-4}
\rowcolor{avgbg}\quad Top-3 Avg. & 87.21 & \textbf{87.48} & \textcolor{green!50!black}{+0.31} \\
\rowcolor{avgbg}\quad Overall Avg. & 83.26 & 83.40 & \textcolor{green!50!black}{+0.17} \\
\bottomrule
\end{tabular}
\end{table}

\paragraph{Modality conditioning.} We first isolate the benefit of modality conditioning by
comparing RADEO with a standard Vision Transformer~\citep{dosovitskiy2020image}
trained on the same 1M-image subset, evaluated on five modalities chosen to
span different anatomical regions, acquisition physics, and visual appearance.
Conditioning improves performance on most of the evaluated modalities and
metrics, with an average accuracy gain of 1.4 percentage points over the
unconditioned baseline (cf. Table~\ref{tab:c-vs-n}, Appendix \ref{app:modality}).

\paragraph{Cross-modal transfer.} 
The learned conditioning vectors provide a way to examine relationships between imaging modalities in RADEO. Figure~\ref{fig:matrix} (Appendix \ref{app:modality}) shows the pairwise $\ell_2$ distances between these vectors, with each column corresponding to a reference modality. For example, CT-PET is closest to MRI, followed by OCT, and is relatively distant from dermoscopy. These relationships motivate a testable question: \emph{Does adding training data from one modality improve performance on other modalities that are nearby in the conditioning space?} This question is particularly relevant in medical imaging, where data availability varies substantially across modalities.

To investigate cross-modal transfer, we conduct controlled experiments in which we add 200,000 disjoint images from a single modality to the 1M-image subset and retrain using identical configuration. We assess transfer to the three closest modalities in the learned conditioning space. As shown in Table~\ref{tab:ablation-extra-modality}, the additional images improve performance on the corresponding modality and also benefit related modalities whose pretraining data remain unchanged. For example, adding CT images improves performance on MRI and OCT, the two modalities closest to CT-PET in the conditioning space. These results suggest that proximity in this space may indicate opportunities for cross-modal transfer, with RADEO's shared, modality-conditioned encoder allowing additional data from one modality to benefit related modalities.

\section{Methods}\label{sec:methods}
This section is organized into five subsections. We first describe our data collection and curation strategy in Section~\ref{sec:dataset-construction}, followed by the RADEO architecture in Section~\ref{sec:architecture} and the robust contrastive learning framework in Section~\ref{sec:cl}. We then detail the experimental setup in Section~\ref{sec:experimental-setup}. Finally, we review related work in Section~\ref{sec:related-works}.

\subsection{Pretraining Dataset Construction}
\label{sec:dataset-construction}
We aggregate medical imaging data from hundreds of public and licensed sources. For each data source, we retain the original images alongside their modality information and anatomical regions. The collected data span 14 source modalities, which we map into 10 broad medical imaging families. To standardize diverse input formats, encompassing 2D images, 3D volumes, and video sequences, into a unified 2D image corpus, we sample every other slice along the axial, sagittal, and coronal planes of 3D volumes and every other frame from videos. Rule-based filters then remove uninformative content, discarding images that are more than 95\% uniform (black, white, or gray), heavily pixelated, or noisy. All retained images are standardized as 16-bit PNGs with an image size of \(224\times224\) pixels, yielding a pretraining corpus of approximately 60~million images.


\begin{figure}[!htpb]
    \centering
    \begin{subfigure}{0.55\linewidth}
        \centering
        \includegraphics[width=\linewidth]{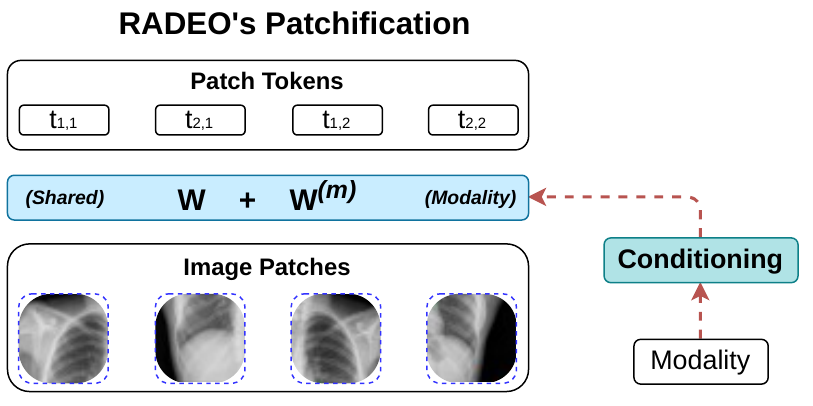}
        \caption{}
        \label{fig:patchification}
    \end{subfigure}

    \vspace{0.3em}

    \begin{subfigure}{0.70\linewidth}
        \centering
        \includegraphics[width=\linewidth]{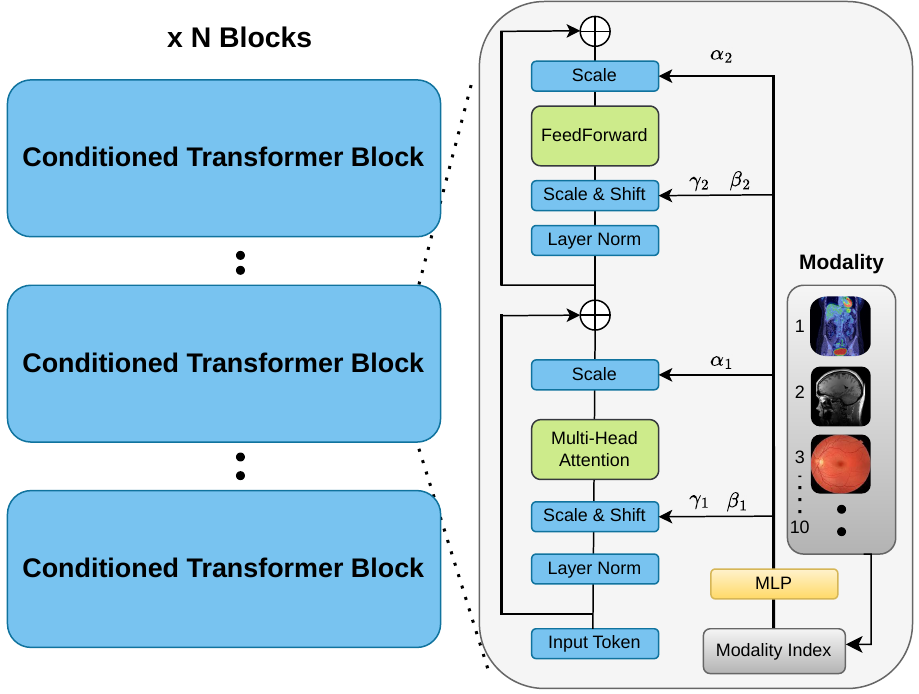}
        \caption{}
        \label{fig:adaln}
    \end{subfigure}

    \vspace{0.3em}

    \begin{subfigure}{0.65\linewidth}
        \centering
        \includegraphics[width=\linewidth]{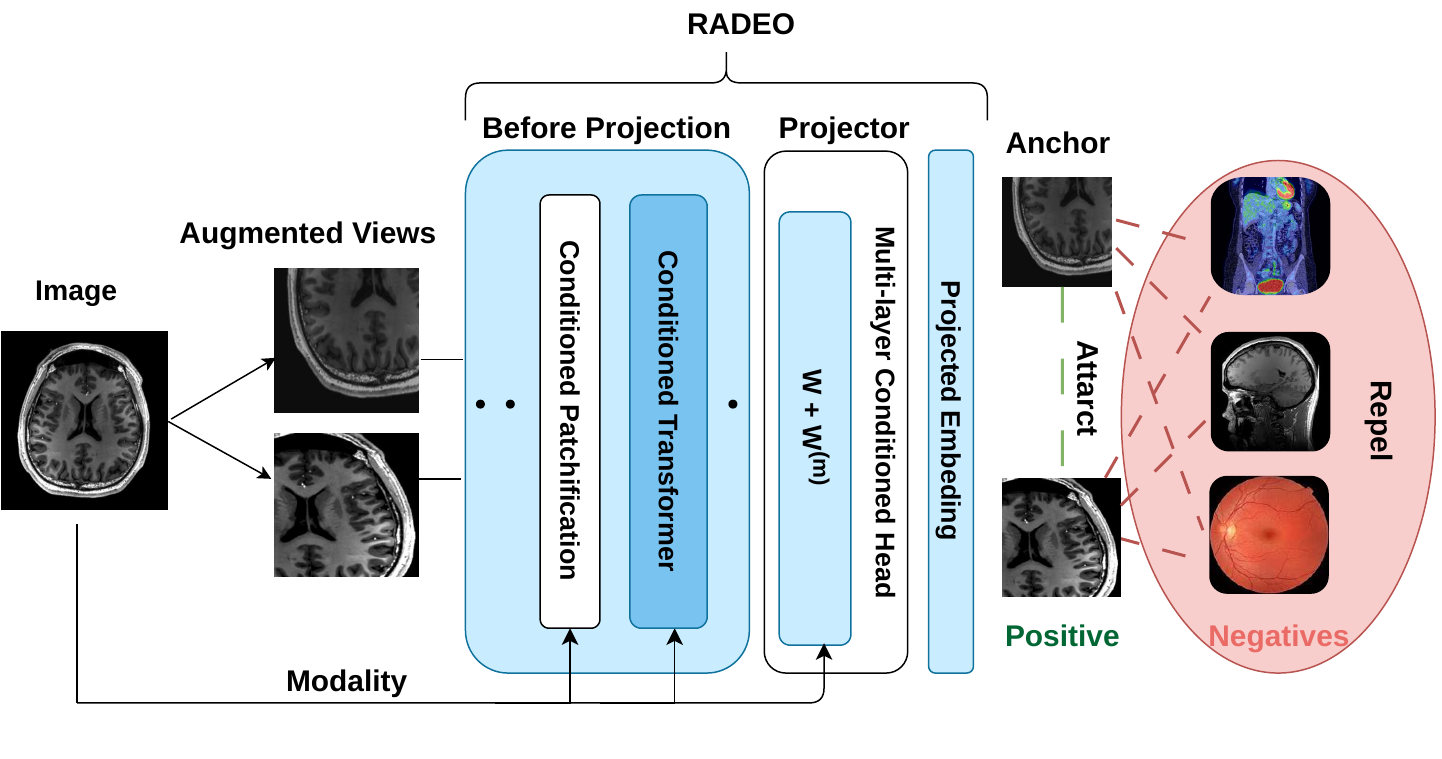}
        \caption{}
        \label{fig:projector}
    \end{subfigure}

\caption{Modality conditioning in RADEO. (a) Shared and modality-conditioned patchification. (b) Transformer block with modality conditioning based on adaptive layer normalization~\citep{peebles2023scalablediffusionmodelstransformers}. (c) Contrastive learning with a modality-conditioned projection head. The projected representations of two augmented views of the same image are pulled together, while those of different images in the batch are pushed apart.}
    \label{fig:radeo-conditioning}
\end{figure}

\subsection{Architecture}
\label{sec:architecture}

We divide the architecture into four main components as follows:

\paragraph{Modality conditioning.}
Let $x$ denote an input image with height $H$ and width $W$ and $m \in \{1, \ldots, K\}$ denote its corresponding modality index, where $K = 10$ denotes the number of unified modality groups in our corpus.
Each modality is associated with a learnable conditioning vector $c_m \in \mathbb{R}^{d_c}$ ($d_c = 128$) retrieved from an embedding table $\mathbf{E} \in \mathbb{R}^{K \times d_c}$ and optimized jointly with the model.

\paragraph{Patchification.}
Following standard ViT patchification~\citep{dosovitskiy2020image}, we divide $x$ into $N = HW/P^2$ non-overlapping patches $\{p_i\}_{i=1}^{N}$, each of spatial size $P \times P$.
Each flattened patch $p_i$ is linearly projected into a $d$-dimensional embedding $e_i = (W + W^{(m)})p_i + b$, where $W, W^{(m)}$ are the shared and modality-specific projection weights, respectively, and $b \in \mathbb{R}^{d}$ is a bias term.
The shared weights $W$ capture structural patterns common across modalities, while the modality-specific weights $W^{(m)}$ allow the projection to adapt to differences in input distributions across modalities (e.g., color and intensity distributions), as illustrated in Fig.~\ref{fig:patchification}.

\paragraph{Conditioned Transformer backbone.}
To enable the shared Transformer backbone to adapt its processing to the characteristics of each modality, we condition each block using adaptive layer normalization (AdaLN)~\citep{peebles2023scalablediffusionmodelstransformers}, as illustrated in Fig.~\ref{fig:adaln}.
Specifically, the modality embedding $c_m$ is used to generate six modulation parameters: shift $\beta$, scale $\gamma$, and residual gate $\alpha$ for both the attention and feed-forward sublayers.
These parameters modulate the activations of each block according to the input modality, while the backbone weights remain shared across modalities.
We use the final \texttt{[CLS]} token output, $\mathbf{h}_L^{\texttt{[CLS]}}$, as the latent image representation.

\paragraph{Projection head.} Following the contrastive projection-head design of~\citep{chen2020simple}, $\mathbf{h}_L^{\texttt{[CLS]}}$ is mapped to the final embedding space via a two-layer MLP with layer normalization. We apply the same shared-plus-modality-specific structure ($W + W^{(m)}$ for $m \in \{1, \ldots, K\}$) as in the patchification layer, configured with a hidden width of $d_h = 2048$ and output dimension $d_z = 256$. The resulting embedding is $\ell_2$-normalized as $\hat{z} = z / \lVert z \rVert_2$.

\subsection{Contrastive Learning \& Optimization}
\label{sec:cl}
To train RADEO, we adopt contrastive learning, a self-supervised paradigm that
learns representations directly from images: we generate two views of each
image, and optimize the contrastive objective to pull their representations together while
pushing them away from those of other images (Fig.~\ref{fig:projector}).

\paragraph{Notations.}
Let $\mathcal{D} = \{x_1,\dots,x_n\}$ denote the set of training images, and
let $\mathcal{P}$ denote a set of stochastic data augmentation operators, each
of which can be applied to an image to generate a view. Following the
self-supervised contrastive paradigm~\citep{chen2020simple}, each image $x_i$
is transformed by two independently sampled operators $A, A'\in\mathcal{P}$
into two views, $x_{i,1}:=A(x_i)$ and $x_{i,2}:=A'(x_i)$. Let $E(\cdot\,;\boldsymbol{\omega})$ denote the encoder network,
parameterized by $\boldsymbol{\omega}$, that maps a view to an
$\ell_2$-normalized feature representation in $\mathbb{R}^{d}$, and let
$s_{u,v} := E(u;\boldsymbol{\omega})^{\top}E(v;\boldsymbol{\omega})$ denote the
cosine similarity between any two views $u$ and $v$. For an anchor $i$, let
$\mathcal{D}_i^- := \{A(x) : A\in\mathcal{P},\,
x\in\mathcal{D}\setminus\{x_i\}\}$ denote its negative candidates, namely augmented views of every training image other
than $x_i$. Thus $s_{i_1,i_2}$ denotes the positive-pair similarity between views
$x_{i,1}$ and $x_{i,2}$, while $s_{i_1,j}$ denotes the similarity between
view $x_{i,1}$ and a negative view $x_j\in\mathcal{D}_i^-$. Finally, a mini-batch $\mathcal{B}\subseteq\mathcal{D}$
contains $B=|\mathcal{B}|$ images, and $\mathcal{B}_i^-$ denotes its negative
set, defined in the same way over $\mathcal{B}$.

\paragraph{Robust global contrastive loss (RGCL).}
Standard mini-batch contrastive objectives sample
negatives exclusively from the current mini-batch and therefore require large
batch sizes $B$~\citep{chen2020simple}. We instead follow the FastCLIP framework~\citep{wei2024fastclip} and adopt the robust
global contrastive loss that defines the negative candidate set over the entire dataset,
contrasting each anchor against all of $\mathcal{D}_i^-$ rather than only the
negatives present in a mini-batch. For an anchor $i$, with a learnable
temperature $\tau>0$, a hyperparameter $\rho\ge0$, and $\varepsilon>0$ for
numerical stability, let
$\Phi(\boldsymbol{\omega}, i, A, A', \mathcal{D}) = \frac{1}{n}
 \sum_{x_j \in \mathcal{D}_i^-}
 \exp\big((\mathbf{s}_{i_1, j} - \mathbf{s}_{i_1, i_2})/\tau\big)$
and
We optimize the following robust global contrastive objective: 
\begin{align}
\label{eq:rgcl}
\min_{\boldsymbol{\omega}, \tau}\mathcal{L}_{\mathrm{RGCL}}(\boldsymbol{\omega})
  := \frac{\tau}{n}\sum_{i=1}^{n}
    \left[
      \mathbb E_{A,A'\sim\mathcal P}\log\!\big(\varepsilon+\Phi(\boldsymbol{\omega},i,A, A', \mathcal{D})\big)
      +  \rho
    \right].
\end{align}
Because $\Phi(.)$ depends on the full data, direct optimization
using mini-batches introduces gradient bias. Following
SogCLR~\citep{yuan2022provable}, we track this term using per-sample moving-average estimator and optimize $\boldsymbol{\omega}$ and $\tau$ with
AdamW~\citep{kingma2014adam}.  

\subsection{Experimental Setup}
\label{sec:experimental-setup}

This section describes RADEO's implementation details and the evaluation protocols, datasets, and metrics used throughout our experiments.

\subsubsection{Training Details}

We train RADEO on the full 60M-image corpus at $224\times224$ image size, streamed in WebDataset format, using the ViT-B/16 configuration with the conditioning mechanisms of Section~\ref{sec:architecture}. Following the
distributed training approach of \citep{wei2024fastclip}, training runs on 64 NVIDIA H200 GPUs across 8 nodes with a per-device batch size of 256, giving a global batch size of 16{,}384. More details are provided in Table~\ref{tab:hyp} (Appendix \ref{secA1}).
 
We follow standard data augmentation strategies to generate two views of each image under the same stochastic policy such as random resized cropping to $224\times224$, horizontal flipping, brightness and
contrast jitter, and various random affine transforms.
 
Following prior medical and pathology foundation models~\citep{kaplan2025train,sellergren2025medgemma}, we initialize the shared backbone from ImageNet-pretrained weights; the modality-conditioned components
have no counterpart in that checkpoint and are initialized randomly. 

\subsubsection{Evaluation Details}
\label{evaluation}

\paragraph{Linear probing.}
All downstream evaluations use linear probing, a standard protocol for assessing the quality of pretrained encoders. The pretrained backbone remains frozen throughout downstream training, and a classification head that maps the encoded representation dimension to classification logits is the only trainable component. For single-image classification, the classification head is just a linear layer, and for multi-instance learning, it consists of an attention-based pooling layer and a linear head.  We apply the same linear-probing procedure to all models, following the protocol described in Fig.~\ref{fig:lincls-steps} (Appendix \ref{secA1}), with a batch size of 128 unless otherwise specified. For RADEO, the modality label is also provided to the frozen backbone during downstream training and evaluation to enable modality conditioning.

\paragraph{Single-image classification public datasets.}
We evaluate models on sixteen public classification benchmarks spanning multiple imaging modalities (Table~\ref{tab:eval_datasets}, Appendix \ref{app:datasets}). Following the protocol of MedMNISTv2~\citep{yang2023medmnist}, for each dataset, we use the designated test set when available. Otherwise, we hold out 20\% of the data for testing. We split the remaining training data into 80\% for training and 20\% for validation, and
report the mean and standard deviation of the evaluation metrics over three random seeds, each with a different
training/validation split.

\paragraph{Multi-instance learning public datasets.}
To evaluate representation quality in a multi-instance setting, we use MIDAM~\citep{zhu2023provable} to train an attention-based MIL classifier on frozen backbone features. At each training step, we sample a fixed number of instances from each bag, while maintaining a positive-to-negative bag sampling ratio of 0.5 where applicable.  The MIL datasets and their corresponding dataset statistics are summarized in Table~\ref{tab:mil_datasets} (Appendix \ref{app:datasets}).  
We follow the splitting protocol described above and report the mean and standard deviation of each evaluation metric across five random seeds.

\paragraph{Private datasets.}
We evaluate RADEO on three private datasets collected at Houston Methodist Hospital in Texas across three imaging modalities, namely CT, OCT and Fundus. For CT, we construct 12  multi-instance learning tasks. For OCT and fundus imaging, we construct 7 single-image classification tasks for each modality. Detailed description of these tasks is presented in Table~\ref{tab:external_tasks} (Appendix \ref{app:datasets}). We follow the evaluation protocol used for the public single-image datasets and report the mean and standard deviation of each metric across three random seeds.

\subsection{Related Works}
\label{sec:related-works}

We focus our attention on encoder models and organize existing medical foundation models by the source of supervision used during pretraining. One class uses weak semantic supervision from paired text, reports, captions, or other annotations, typically through vision--language models (VLMs). A second class learns visual representations directly from images through self-supervised objectives, without paired text or task-specific labels. Within this vision-only class, models can be further distinguished by whether they are pretrained on a single imaging modality or across multiple modalities. We review these directions below and discuss how they motivate RADEO, a multi-modality medical imaging foundation model within the broader class of vision foundation models (VFMs).

\paragraph{Vision--Language Models.}
Medical images can be paired with radiology reports, captions, and other textual descriptions that provide semantic supervision for representation learning. Vision--language models exploit this information by aligning images with associated text. \textit{BioMedCLIP}~\citep{zhang2023biomedclip}, developed by Microsoft Research, applies CLIP-style contrastive learning to large-scale biomedical image--text pairs from PMC-15M~\citep{zhang2025multimodal}, while \textit{PubMedCLIP}~\citep{eslami2023pubmedclip} adapts CLIP to biomedical imagery using image--caption pairs from ROCO~\citep{ruckert2024rocov2}. More recently, \textit{MedSigLIP}~\citep{sellergren2025medgemma} extends this paradigm with a 400M-parameter vision encoder and a similarly sized text encoder, totaling approximately 800M parameters during pretraining. It uses a sigmoid-based image--text contrastive objective and approximately 30 million image--text or image--label pairs for pretraining. It is initialized from SigLIP~\citep{zhai2023sigmoid}, pretrained on the WebLI corpus containing 10 billion image--text pairs. Its vision encoder is subsequently used in Google DeepMind's MedGemma~\citep{sellergren2025medgemma}. Although these approaches benefit from the semantic information provided by language, they depend on the availability and quality of paired image--text data and optimize visual representations jointly with cross-modal alignment. All of these vision--language models rely on the contrastive image--text learning framework popularized by CLIP~\citep{radford2021learning}. 

\paragraph{Single Modality Vision Foundation Models.}
A substantial body of work on medical vision foundation models focuses on individual imaging modalities, using modality-specific datasets to learn representations tailored to their acquisition processes and clinical settings. For comparison, we select four modality-specific models: \textit{MRI-CORE} for MRI~\citep{dong2025mri}, pretrained on 6 million slices from over 110,000 MRI volumes spanning 18 body locations; \textit{Rad-DINO} for X-ray~\citep{perez2025exploring}, pretrained on 850,000 images from public and private sources; \textit{EndoViT} for endoscopy~\citep{batic2024endovit}, pretrained on Endo700k, a large publicly available corpus compiled from nine minimally invasive surgery datasets; and \textit{OpenMidnight} for pathology~\citep{kaplan2025train}, developed by Sophont AI and pretrained on 96 million histopathology patches. These models span a range of architectures and parameter counts (Table~\ref{tab:model-sizes}).

These modality-specific foundation models adopt self-supervised learning paradigms. MRI-CORE, RAD-DINO, and OpenMidnight build on DINOv2~\citep{oquab2023dinov2}, which combines image-level and patch-level objectives to learn visual representations without manual annotations. EndoViT instead adopts the masked autoencoder (MAE) framework~\citep{he2022masked}, learning spatial and contextual representations by reconstructing the pixel values of masked image patches.

Modality-specific pretraining is motivated by substantial differences in image appearance, spatial structure, and diagnostic cues across medical imaging modalities. However, restricting representation learning to a single imaging domain limits opportunities to exploit the diversity of data available across modalities. This motivates investigating whether visual knowledge can transfer across modalities and whether heterogeneous medical images can jointly support more general representations.

\paragraph{Multi-Modality Vision Foundation Models.}
Multi-modality vision foundation models learn from heterogeneous medical images without requiring paired text or manual task annotations. For example, \textit{OmniRad}~\citep{zedda2026omnirad} extends self-supervised pretraining across radiological modalities, including X-ray, CT, and MRI, pretraining on over 1.2 million radiological images following DINOv2~\citep{oquab2023dinov2}. Beyond radiology, \textit{BioVFM}~\citep{liu2025biovfm} investigates scaling self-supervised biomedical vision models across eight modalities using  a dataset of 21M 2D images, spanning microscopic cellular imagery to macroscopic whole-body imaging. Its 630M-parameter encoder is likewise trained following DINOv2.

\section{Discussion and Future Work}
\label{sec:discussion}
We began this work with a question: \emph{Can self-supervised pretraining on large-scale data across multiple medical imaging modality groups by explicitly accommodating modality differences improve generalization within each modality while retaining the benefits of cross-modality transfer?} Our results suggest that it can. Pretrained on 60 million images spanning ten imaging modalities without paired text or medical annotations beyond modality labels, RADEO achieves the best mean rank across 23 evaluation datasets while using 4--11$\times$ fewer parameters than the largest baselines. Its strength lies in consistent performance across diverse tasks and imaging modalities, rather than gains concentrated in a single domain.

Our findings suggest that unified pretraining can benefit a broad range of medical imaging modalities, including those with limited training data. RADEO combines a shared encoder with modality conditioning, allowing heterogeneous images to contribute to a common backbone while accounting for modality-specific differences. The conditioning mechanism  explicitly incorporates modality information, enabling shared representation learning while preserving distinctions between modalities in the embedding space (cf. the TSNE plot of some learned embeddings vectors of different modalities in Fig.~\ref{fig:radeo-arch}). Complementary attention-map visualizations in Fig.~\ref{fig:attn-maps} (Appendix \ref{app:miscl}) provide a qualitative view of the spatial patterns learned across modalities . As shown in Table~\ref{tab:specialists}, RADEO remains competitive with models specialized for individual modalities, suggesting that a unified model trained on a diverse corpus can achieve strong modality-specific performance without relying exclusively on data from that modality.

The scaling study further highlights the value of expanding the pretraining corpus (Table~\ref{tab:scale-acc-auc}, Appendix \ref{app:data-scaling}). Some of the largest gains occurred in sparsely represented modalities, including fundus imaging and OCT. This finding is consistent with the broader observation that increasing pretraining data can improve downstream performance. It also raises the possibility that data-scarce modalities benefit from visual structure learned across the wider corpus. 

The learned conditioning space may help identify promising directions for cross-modal transfer. As shown in Table~\ref{tab:ablation-extra-modality}, adding images from one modality can improve performance on other modalities that are close to it in the conditioning space. This observation suggests a potential way to guide data collection: when images from a target modality are scarce, collecting additional images from a related, more accessible modality may help improve performance on the target. For example, additional ultrasound images might benefit OCT, or additional fundus images might benefit dermoscopy, if these modalities share useful visual structure. More broadly, our results suggest that both the breadth of a pretraining corpus and its depth within individual modalities may matter when developing foundation models for data-scarce imaging domains.

A few limitations motivate future work. First, our contrastive objective operates on the image-level representation (\texttt{[CLS]} token), leaving patch tokens without direct supervision. Their spatial representations therefore emerge indirectly through the image-level objective. To assess this, we evaluate two semantic segmentation tasks: brain-tumor segmentation in 2D MRI slices from BRISC2025~\citep{fateh2026brisc} and breast-lesion segmentation in ultrasound images from BUSI~\citep{aumente2025multi}. We report the Dice similarity coefficient score, which quantifies spatial overlap between predicted and ground-truth binary masks which assess image-level segmentation. As shown in Table~\ref{tab:segmentation} (Appendix \ref{app:miscl}), RADEO ranks fifth among the eleven models evaluated, while remaining within two percentage points of the strongest model, BioVFM. BioVFM uses a ViT-Huge encoder approximately six times larger than RADEO and DINOv2 pretraining~\citep{oquab2023dinov2}, which includes explicit patch-level supervision. Incorporating a patch-level objective is therefore a promising direction for improving dense prediction performance without changing RADEO's architecture. 

Second, RADEO is pretrained and evaluated at an input image size of $224\times224$ pixels, and we adopt the same image size across models to maintain a consistent evaluation protocol. Although this standardization controls input dimensions, resizing may obscure fine-grained anatomical detail. Extending RADEO to support training and inference across multiple image sizes, together with evaluation at both a common image size and each model's native input size, is an important direction for future work.

\section*{Declarations}
The RADEO model checkpoints will be made publicly available upon acceptance of the manuscript for publication.

\section*{Acknowledgements}
We gratefully acknowledge the support of the VISION supercomputing team at Texas A\&M University. We also thank OptMAI lab members Xingyu Chen, Siqi Guo, Linli Zhou, and Gang Li for their contributions to constructing the training dataset. This work was partially supported by NSF award \#2306572. K. Myers also acknowledges the support of Hagler Institute for Advanced Study at Texas A\&M University.

\vskip 0.2in
\bibliography{sample}

\begin{thebibliography}{50}
\providecommand{\natexlab}[1]{#1}
\providecommand{\url}[1]{\texttt{#1}}
\expandafter\ifx\csname urlstyle\endcsname\relax
  \providecommand{\doi}[1]{doi: #1}\else
  \providecommand{\doi}{doi: \begingroup \urlstyle{rm}\Url}\fi

\bibitem[Acevedo et~al.(2020)Acevedo, Merino, Alf{\'e}rez, Molina, Boldu, and Rodellar]{acevedo2020blood}
Andrea Acevedo, Anna Merino, Santiago Alf{\'e}rez, {\'A}ngel Molina, Laura Boldu, and Jos{\'e} Rodellar.
\newblock A dataset of microscopic peripheral blood cell images for development of automatic recognition systems.
\newblock \emph{Data in Brief}, 30:\penalty0 105474, 2020.

\bibitem[Angelov and Soares(2020)]{angelov2020explainable}
Plamen Angelov and Eduardo Soares.
\newblock Explainable-by-design approach for covid-19 classification via ct-scan.
\newblock 2020.

\bibitem[Aumente-Maestro et~al.(2025)Aumente-Maestro, D{\'\i}ez, and Remeseiro]{aumente2025multi}
Carlos Aumente-Maestro, Jorge D{\'\i}ez, and Beatriz Remeseiro.
\newblock A multi-task framework for breast cancer segmentation and classification in ultrasound imaging.
\newblock \emph{Computer methods and programs in biomedicine}, 260:\penalty0 108540, 2025.

\bibitem[Bati{\'c} et~al.(2024)Bati{\'c}, Holm, {\"O}zsoy, Czempiel, and Navab]{batic2024endovit}
Dominik Bati{\'c}, Felix Holm, Ege {\"O}zsoy, Tobias Czempiel, and Nassir Navab.
\newblock Endovit: pretraining vision transformers on a large collection of endoscopic images.
\newblock \emph{International Journal of Computer Assisted Radiology and Surgery}, 19\penalty0 (6):\penalty0 1085--1091, 2024.

\bibitem[Bilic et~al.(2023)Bilic, Christ, Li, Vorontsov, Ben-Cohen, Kaissis, Szeskin, Jacobs, Mamani, Chartrand, et~al.]{bilic2023liver}
Patrick Bilic, Patrick Christ, Hongwei~Bran Li, Eugene Vorontsov, Avi Ben-Cohen, Georgios Kaissis, Adi Szeskin, Colin Jacobs, Gabriel Efrain~Humpire Mamani, Gabriel Chartrand, et~al.
\newblock The liver tumor segmentation benchmark (lits).
\newblock \emph{Medical image analysis}, 84:\penalty0 102680, 2023.

\bibitem[Bommasani et~al.(2021)Bommasani, Hudson, Adeli, Altman, Arora, von Arx, Bernstein, Bohg, Bosselut, Brunskill, et~al.]{bommasani2021opportunities}
Rishi Bommasani, Drew~A Hudson, Ehsan Adeli, Russ Altman, Simran Arora, Sydney von Arx, Michael~S Bernstein, Jeannette Bohg, Antoine Bosselut, Emma Brunskill, et~al.
\newblock On the opportunities and risks of foundation models.
\newblock \emph{arXiv preprint arXiv:2108.07258}, 2021.

\bibitem[Borkowski et~al.(2019)Borkowski, Bui, Thomas, Wilson, DeLand, and Mastorides]{borkowski2019lc25000}
Andrew~A. Borkowski, Marilyn~M. Bui, L.~Brannon Thomas, Catherine~P. Wilson, Lauren~A. DeLand, and Stephen~M. Mastorides.
\newblock Lung and colon cancer histopathological image dataset (lc25000).
\newblock \emph{arXiv preprint arXiv:1912.12142}, 2019.

\bibitem[Brown et~al.(2020)Brown, Mann, Ryder, Subbiah, Kaplan, Dhariwal, Neelakantan, Shyam, Sastry, Askell, et~al.]{brown2020language}
Tom Brown, Benjamin Mann, Nick Ryder, Melanie Subbiah, Jared~D Kaplan, Prafulla Dhariwal, Arvind Neelakantan, Pranav Shyam, Girish Sastry, Amanda Askell, et~al.
\newblock Language models are few-shot learners.
\newblock \emph{Advances in neural information processing systems}, 33:\penalty0 1877--1901, 2020.

\bibitem[Burgos-Artizzu et~al.(2020)Burgos-Artizzu, Coronado-Guti{\'e}rrez, Valenzuela-Alcaraz, Bonet-Carne, Eixarch, Crispi, and Gratac{\'o}s]{burgos2020evaluation}
Xavier~P Burgos-Artizzu, David Coronado-Guti{\'e}rrez, Brenda Valenzuela-Alcaraz, Elisenda Bonet-Carne, Elisenda Eixarch, Fatima Crispi, and Eduard Gratac{\'o}s.
\newblock Evaluation of deep convolutional neural networks for automatic classification of common maternal fetal ultrasound planes.
\newblock \emph{Scientific Reports}, 10\penalty0 (1):\penalty0 10200, 2020.

\bibitem[Calabrese et~al.(2022)Calabrese, Villanueva-Meyer, Rudie, Rauschecker, Baid, Bakas, Cha, Mongan, and Hess]{calabrese2022ucsfpdgm}
Evan Calabrese, Javier~E. Villanueva-Meyer, Jeffrey~D. Rudie, Andreas~M. Rauschecker, Ujjwal Baid, Spyridon Bakas, Soonmee Cha, John~T. Mongan, and Christopher~P. Hess.
\newblock The university of california san francisco preoperative diffuse glioma mri dataset.
\newblock \emph{Radiology: Artificial Intelligence}, 4\penalty0 (6):\penalty0 e220058, 2022.
\newblock \doi{10.1148/ryai.220058}.

\bibitem[Chen et~al.(2020)Chen, Kornblith, Norouzi, and Hinton]{chen2020simple}
Ting Chen, Simon Kornblith, Mohammad Norouzi, and Geoffrey Hinton.
\newblock A simple framework for contrastive learning of visual representations.
\newblock In \emph{International conference on machine learning}, pages 1597--1607. PmLR, 2020.

\bibitem[Deng et~al.(2009)Deng, Dong, Socher, Li, Li, and Fei-Fei]{deng2009imagenet}
Jia Deng, Wei Dong, Richard Socher, Li-Jia Li, Kai Li, and Li~Fei-Fei.
\newblock Imagenet: A large-scale hierarchical image database.
\newblock In \emph{2009 IEEE conference on computer vision and pattern recognition}, pages 248--255. Ieee, 2009.

\bibitem[Dong et~al.(2025)Dong, Chen, Gu, Konz, Chen, Li, and Mazurowski]{dong2025mri}
Haoyu Dong, Yuwen Chen, Hanxue Gu, Nicholas Konz, Yaqian Chen, Qihang Li, and Maciej~A Mazurowski.
\newblock Mri-core: a foundation model for magnetic resonance imaging.
\newblock \emph{arXiv preprint arXiv:2506.12186}, 2025.

\bibitem[Dosovitskiy(2020)]{dosovitskiy2020image}
Alexey Dosovitskiy.
\newblock An image is worth 16x16 words: Transformers for image recognition at scale.
\newblock \emph{arXiv preprint arXiv:2010.11929}, 2020.

\bibitem[Eslami et~al.(2023)Eslami, Meinel, and De~Melo]{eslami2023pubmedclip}
Sedigheh Eslami, Christoph Meinel, and Gerard De~Melo.
\newblock Pubmedclip: How much does clip benefit visual question answering in the medical domain?
\newblock In \emph{Findings of the association for computational linguistics: EACL 2023}, pages 1181--1193, 2023.

\bibitem[Fateh et~al.(2026)Fateh, Rezvani, Moayedi, Rezvani, Fateh, Fateh, and Abolghasemi]{fateh2026brisc}
Amirreza Fateh, Yasin Rezvani, Sara Moayedi, Sadjad Rezvani, Fatemeh Fateh, Mansoor Fateh, and Vahid Abolghasemi.
\newblock Brisc: Annotated dataset for brain tumor segmentation and classification.
\newblock \emph{Scientific Data}, 13\penalty0 (1):\penalty0 361, 2026.

\bibitem[Flanders et~al.(2020)Flanders, Prevedello, Shih, Halabi, Kalpathy-Cramer, Ball, Bernal, Burns, Freymann, Kirby, et~al.]{flanders2020rsna}
Adam~E. Flanders, Luciano~M. Prevedello, Gregory Shih, Safwan~S. Halabi, Jayashree Kalpathy-Cramer, Robert Ball, Jose Bernal, Joseph~E. Burns, John~B. Freymann, Justin~S. Kirby, et~al.
\newblock Construction of a machine learning dataset through collaboration: The rsna 2019 brain ct hemorrhage challenge.
\newblock \emph{Radiology: Artificial Intelligence}, 2\penalty0 (3):\penalty0 e190211, 2020.
\newblock \doi{10.1148/ryai.2020190211}.

\bibitem[Gelasca et~al.(2008)Gelasca, Byun, Obara, and Manjunath]{gelasca2008}
Elza~D. Gelasca, Jinho Byun, Boguslaw Obara, and B.~S. Manjunath.
\newblock Evaluation and benchmark for biological image segmentation.
\newblock In \emph{Proceedings of the 15th IEEE International Conference on Image Processing (ICIP)}, pages 1816--1819. IEEE, 2008.
\newblock \doi{10.1109/ICIP.2008.4712133}.

\bibitem[Groh et~al.(2021)Groh, Harris, Soenksen, Lau, Han, Kim, Koochek, and Badri]{groh2021evaluating}
Matthew Groh, Caleb Harris, Luis Soenksen, Felix Lau, Rachel Han, Aerin Kim, Arash Koochek, and Omar Badri.
\newblock Evaluating deep neural networks trained on clinical images in dermatology with the fitzpatrick 17k dataset.
\newblock In \emph{2021 IEEE/CVF Conference on Computer Vision and Pattern Recognition Workshops (CVPRW)}, pages 1820--1828. IEEE, 2021.

\bibitem[He et~al.(2022)He, Chen, Xie, Li, Doll{\'a}r, and Girshick]{he2022masked}
Kaiming He, Xinlei Chen, Saining Xie, Yanghao Li, Piotr Doll{\'a}r, and Ross Girshick.
\newblock Masked autoencoders are scalable vision learners.
\newblock In \emph{2022 IEEE/CVF conference on computer vision and pattern recognition (CVPR)}, pages 15979--15988. IEEE, 2022.

\bibitem[Kaplan et~al.(2025)Kaplan, Grandhi, Lane, Warner, Abraham, and Scotti]{kaplan2025train}
Daniel Kaplan, Ratna~Sagari Grandhi, Connor Lane, Benjamin Warner, Tanishq~Mathew Abraham, and Paul~S Scotti.
\newblock How to train a state-of-the-art pathology foundation model with \$1.6 k.
\newblock \emph{Sophont Blog}, 2025.

\bibitem[Kather et~al.(2018)Kather, Halama, and Marx]{kather2018100}
Jakob~Nikolas Kather, Niels Halama, and Alexander Marx.
\newblock 100,000 histological images of human colorectal cancer and healthy tissue.
\newblock \emph{(No Title)}, 2018.

\bibitem[Khan et~al.(2025)Khan, Leem, See, Wong, Zhang, and Fang]{khan2025comprehensive}
Wasif Khan, Seowung Leem, Kyle~B See, Joshua~K Wong, Shaoting Zhang, and Ruogu Fang.
\newblock A comprehensive survey of foundation models in medicine.
\newblock \emph{IEEE Reviews in Biomedical Engineering}, 2025.

\bibitem[Kingma and Ba(2014)]{kingma2014adam}
Diederik~P Kingma and Jimmy Ba.
\newblock Adam: A method for stochastic optimization.
\newblock \emph{arXiv preprint arXiv:1412.6980}, 2014.

\bibitem[Liu et~al.(2025)Liu, Zhou, Huang, Yang, Song, Tan, Liang, and Wang]{liu2025biovfm}
Jiarun Liu, Hong-Yu Zhou, Weijian Huang, Hao Yang, Dongning Song, Tao Tan, Yong Liang, and Shanshan Wang.
\newblock Biovfm-21m: Benchmarking and scaling self-supervised vision foundation models for biomedical image analysis.
\newblock In \emph{International Workshop on Foundation Models for General Medical AI}, pages 23--33. Springer, 2025.

\bibitem[Ljosa et~al.(2012)Ljosa, Sokolnicki, and Carpenter]{ljosa2012bbbc}
Vebjorn Ljosa, Katherine~L. Sokolnicki, and Anne~E. Carpenter.
\newblock Annotated high-throughput microscopy image sets for validation.
\newblock \emph{Nature Methods}, 9\penalty0 (7):\penalty0 637, 2012.

\bibitem[Marcus et~al.(2007)Marcus, Wang, Parker, Csernansky, Morris, and Buckner]{marcus2007open}
Daniel~S Marcus, Tracy~H Wang, Jamie Parker, John~G Csernansky, John~C Morris, and Randy~L Buckner.
\newblock Open access series of imaging studies (oasis): cross-sectional mri data in young, middle aged, nondemented, and demented older adults.
\newblock \emph{Journal of cognitive neuroscience}, 19\penalty0 (9):\penalty0 1498--1507, 2007.

\bibitem[Naren(2021)]{naren2021retinal}
Obuli~Sai Naren.
\newblock Retinal oct image classification-c8.
\newblock \emph{Doi. org}, 2021.

\bibitem[{Nurmukhammed, T.}(2021)]{aod2021}
{Nurmukhammed, T.}
\newblock Augmented ocular diseases (aod) dataset.
\newblock \url{https://www.kaggle.com/datasets/nurmukhammed7/augemnted-ocular-diseases}, 2021.
\newblock Accessed 2026.

\bibitem[Oquab et~al.(2023)Oquab, Darcet, Moutakanni, Vo, Szafraniec, Khalidov, Fernandez, Haziza, Massa, El-Nouby, et~al.]{oquab2023dinov2}
Maxime Oquab, Timoth{\'e}e Darcet, Th{\'e}o Moutakanni, Huy Vo, Marc Szafraniec, Vasil Khalidov, Pierre Fernandez, Daniel Haziza, Francisco Massa, Alaaeldin El-Nouby, et~al.
\newblock Dinov2: Learning robust visual features without supervision.
\newblock \emph{arXiv preprint arXiv:2304.07193}, 2023.

\bibitem[Peebles and Xie(2023)]{peebles2023scalablediffusionmodelstransformers}
William Peebles and Saining Xie.
\newblock Scalable diffusion models with transformers, 2023.
\newblock URL \url{https://arxiv.org/abs/2212.09748}.

\bibitem[P{\'e}rez-Garc{\'\i}a et~al.(2025)P{\'e}rez-Garc{\'\i}a, Sharma, Bond-Taylor, Bouzid, Salvatelli, Ilse, Bannur, Castro, Schwaighofer, Lungren, et~al.]{perez2025exploring}
Fernando P{\'e}rez-Garc{\'\i}a, Harshita Sharma, Sam Bond-Taylor, Kenza Bouzid, Valentina Salvatelli, Maximilian Ilse, Shruthi Bannur, Daniel~C Castro, Anton Schwaighofer, Matthew~P Lungren, et~al.
\newblock Exploring scalable medical image encoders beyond text supervision.
\newblock \emph{Nature Machine Intelligence}, 7\penalty0 (1):\penalty0 119--130, 2025.

\bibitem[Radford et~al.(2021)Radford, Kim, Hallacy, Ramesh, Goh, Agarwal, Sastry, Askell, Mishkin, Clark, et~al.]{radford2021learning}
Alec Radford, Jong~Wook Kim, Chris Hallacy, Aditya Ramesh, Gabriel Goh, Sandhini Agarwal, Girish Sastry, Amanda Askell, Pamela Mishkin, Jack Clark, et~al.
\newblock Learning transferable visual models from natural language supervision.
\newblock In \emph{International conference on machine learning}, pages 8748--8763. PmLR, 2021.

\bibitem[R{\"u}ckert et~al.(2024)R{\"u}ckert, Bloch, Br{\"u}ngel, Idrissi-Yaghir, Sch{\"a}fer, Schmidt, Koitka, Pelka, Abacha, G.~Seco~de Herrera, et~al.]{ruckert2024rocov2}
Johannes R{\"u}ckert, Louise Bloch, Raphael Br{\"u}ngel, Ahmad Idrissi-Yaghir, Henning Sch{\"a}fer, Cynthia~S Schmidt, Sven Koitka, Obioma Pelka, Asma~Ben Abacha, Alba G.~Seco~de Herrera, et~al.
\newblock Rocov2: Radiology objects in context version 2, an updated multimodal image dataset.
\newblock \emph{Scientific Data}, 11\penalty0 (1):\penalty0 688, 2024.

\bibitem[Sellergren et~al.(2025)Sellergren, Kazemzadeh, Jaroensri, Kiraly, Traverse, Kohlberger, Xu, Jamil, Hughes, Lau, et~al.]{sellergren2025medgemma}
Andrew Sellergren, Sahar Kazemzadeh, Tiam Jaroensri, Atilla Kiraly, Madeleine Traverse, Timo Kohlberger, Shawn Xu, Fayaz Jamil, C{\'\i}an Hughes, Charles Lau, et~al.
\newblock Medgemma technical report.
\newblock \emph{arXiv preprint arXiv:2507.05201}, 2025.

\bibitem[Shih et~al.(2019)Shih, Wu, Halabi, Kohli, Prevedello, Cook, et~al.]{shih2019rsna}
George Shih, Carol~C. Wu, Safwan~S. Halabi, Marc~D. Kohli, Luciano~M. Prevedello, Tessa~S. Cook, et~al.
\newblock Augmenting the national institutes of health chest radiograph dataset with expert annotations of possible pneumonia.
\newblock \emph{Radiology: Artificial Intelligence}, 1\penalty0 (1):\penalty0 e180041, 2019.

\bibitem[Smedsrud et~al.(2021)Smedsrud, Thambawita, Hicks, Gjestang, Nedrejord, N{\ae}ss, Borgli, Jha, Berstad, Eskeland, et~al.]{smedsrud2021kvasir}
Pia~H Smedsrud, Vajira Thambawita, Steven~A Hicks, Henrik Gjestang, Oda~Olsen Nedrejord, Espen N{\ae}ss, Hanna Borgli, Debesh Jha, Tor Jan~Derek Berstad, Sigrun~L Eskeland, et~al.
\newblock Kvasir-capsule, a video capsule endoscopy dataset.
\newblock \emph{Scientific Data}, 8\penalty0 (1):\penalty0 142, 2021.

\bibitem[Tschandl et~al.(2018)Tschandl, Rosendahl, and Kittler]{tschandl2018ham10000}
Philipp Tschandl, Cliff Rosendahl, and Harald Kittler.
\newblock The ham10000 dataset, a large collection of multi-source dermatoscopic images of common pigmented skin lesions.
\newblock \emph{Scientific data}, 5\penalty0 (1):\penalty0 180161, 2018.

\bibitem[Wang et~al.(2017)Wang, Peng, Lu, Lu, Bagheri, and Summers]{wang2017chestxray8}
Xiaosong Wang, Yifan Peng, Le~Lu, Zhiyong Lu, Mohammadhadi Bagheri, and Ronald~M. Summers.
\newblock Chestx-ray8: Hospital-scale chest x-ray database and benchmarks on weakly-supervised classification and localization of common thorax diseases.
\newblock In \emph{IEEE Conference on Computer Vision and Pattern Recognition (CVPR)}, pages 2097--2106, 2017.

\bibitem[Wang et~al.(2022)Wang, Wu, Agarwal, and Sun]{wang2022medclip}
Zifeng Wang, Zhenbang Wu, Dinesh Agarwal, and Jimeng Sun.
\newblock Medclip: Contrastive learning from unpaired medical images and text.
\newblock In \emph{Proceedings of the 2022 Conference on Empirical Methods in Natural Language Processing}, pages 3876--3887, 2022.

\bibitem[Wei et~al.(2024)Wei, Ye, Yonay, Chen, Sun, Tao, and Yang]{wei2024fastclip}
Xiyuan Wei, Fanjiang Ye, Ori Yonay, Xingyu Chen, Baixi Sun, Dingwen Tao, and Tianbao Yang.
\newblock Fastclip: A suite of optimization techniques to accelerate clip training with limited resources.
\newblock \emph{arXiv preprint arXiv:2407.01445}, 2024.

\bibitem[Yang et~al.(2023)Yang, Shi, Wei, Liu, Zhao, Ke, Pfister, and Ni]{yang2023medmnist}
Jiancheng Yang, Rui Shi, Donglai Wei, Zequan Liu, Lin Zhao, Bilian Ke, Hanspeter Pfister, and Bingbing Ni.
\newblock Medmnist v2-a large-scale lightweight benchmark for 2d and 3d biomedical image classification.
\newblock \emph{Scientific data}, 10\penalty0 (1):\penalty0 41, 2023.

\bibitem[Yuan et~al.(2022)Yuan, Wu, Qiu, Du, Zhang, Zhou, and Yang]{yuan2022provable}
Zhuoning Yuan, Yuexin Wu, Zi-Hao Qiu, Xianzhi Du, Lijun Zhang, Denny Zhou, and Tianbao Yang.
\newblock Provable stochastic optimization for global contrastive learning: Small batch does not harm performance.
\newblock In \emph{International Conference on Machine Learning}, pages 25760--25782. PMLR, 2022.

\bibitem[Yuan et~al.(2023)Yuan, Zhu, Qiu, Li, Wang, and Yang]{DBLP:conf/kdd/YuanZQLWY23}
Zhuoning Yuan, Dixian Zhu, Zi{-}Hao Qiu, Gang Li, Xuanhui Wang, and Tianbao Yang.
\newblock Libauc: {A} deep learning library for x-risk optimization.
\newblock In Ambuj~K. Singh, Yizhou Sun, Leman Akoglu, Dimitrios Gunopulos, Xifeng Yan, Ravi Kumar, Fatma Ozcan, and Jieping Ye, editors, \emph{Proceedings of the 29th {ACM} {SIGKDD} Conference on Knowledge Discovery and Data Mining, {KDD} 2023, Long Beach, CA, USA, August 6-10, 2023}, pages 5487--5499. {ACM}, 2023.
\newblock \doi{10.1145/3580305.3599861}.
\newblock URL \url{https://doi.org/10.1145/3580305.3599861}.

\bibitem[Zedda et~al.(2026)Zedda, Loddo, and Di~Ruberto]{zedda2026omnirad}
Luca Zedda, Andrea Loddo, and Cecilia Di~Ruberto.
\newblock Omnirad: A radiological foundation model for multi-task medical image analysis.
\newblock \emph{arXiv preprint arXiv:2602.04547}, 2026.

\bibitem[Zhai et~al.(2023)Zhai, Mustafa, Kolesnikov, and Beyer]{zhai2023sigmoid}
Xiaohua Zhai, Basil Mustafa, Alexander Kolesnikov, and Lucas Beyer.
\newblock Sigmoid loss for language image pre-training.
\newblock In \emph{2023 IEEE/CVF International Conference on Computer Vision (ICCV)}, pages 11941--11952. IEEE, 2023.

\bibitem[Zhang et~al.(2023)Zhang, Xu, Usuyama, Xu, Bagga, Tinn, Preston, Rao, Wei, Valluri, et~al.]{zhang2023biomedclip}
Sheng Zhang, Yanbo Xu, Naoto Usuyama, Hanwen Xu, Jaspreet Bagga, Robert Tinn, Sam Preston, Rajesh Rao, Mu~Wei, Naveen Valluri, et~al.
\newblock Biomedclip: a multimodal biomedical foundation model pretrained from fifteen million scientific image-text pairs.
\newblock \emph{arXiv preprint arXiv:2303.00915}, 2023.

\bibitem[Zhang et~al.(2025)Zhang, Xu, Usuyama, Xu, Bagga, Tinn, Preston, Rao, Wei, Valluri, et~al.]{zhang2025multimodal}
Sheng Zhang, Yanbo Xu, Naoto Usuyama, Hanwen Xu, Jaspreet Bagga, Robert Tinn, Sam Preston, Rajesh Rao, Mu~Wei, Naveen Valluri, et~al.
\newblock A multimodal biomedical foundation model trained from fifteen million image--text pairs.
\newblock \emph{Nejm Ai}, 2\penalty0 (1):\penalty0 AIoa2400640, 2025.

\bibitem[Zhu et~al.(2023{\natexlab{a}})Zhu, Wang, Chen, Wang, Sonka, Wu, and Yang]{DBLP:conf/icml/ZhuWCWSWY23}
Dixian Zhu, Bokun Wang, Zhi Chen, Yaxing Wang, Milan Sonka, Xiaodong Wu, and Tianbao Yang.
\newblock Provable multi-instance deep {AUC} maximization with stochastic pooling.
\newblock In Andreas Krause, Emma Brunskill, Kyunghyun Cho, Barbara Engelhardt, Sivan Sabato, and Jonathan Scarlett, editors, \emph{International Conference on Machine Learning, {ICML} 2023, 23-29 July 2023, Honolulu, Hawaii, {USA}}, volume 202 of \emph{Proceedings of Machine Learning Research}, pages 43205--43227. {PMLR}, 2023{\natexlab{a}}.
\newblock URL \url{https://proceedings.mlr.press/v202/zhu23l.html}.

\bibitem[Zhu et~al.(2023{\natexlab{b}})Zhu, Wang, Chen, Wang, Sonka, Wu, and Yang]{zhu2023provable}
Dixian Zhu, Bokun Wang, Zhi Chen, Yaxing Wang, Milan Sonka, Xiaodong Wu, and Tianbao Yang.
\newblock Provable multi-instance deep auc maximization with stochastic pooling.
\newblock In \emph{International Conference on Machine Learning}, pages 43205--43227. PMLR, 2023{\natexlab{b}}.

\end{thebibliography}

\newpage
\begin{appendices}

\section*{Appendices}

\section{Comprehensive Results}
\label{app:results}

We compare RADEO with several classes of vision foundation models and vision--language models across a range of downstream tasks. Tables~\ref{tab:app-acc-vlm}--\ref{tab:app-auc-gen} report results on public single-image datasets, Table~\ref{tab:mil_auc} presents results on public multi-instance learning datasets, and Tables~\ref{tab:med-embed-nuclear_perfusion_ct-a}--\ref{tab:radeo-sheet-modality-acc} summarize results on external datasets.

\begin{table}[htbp]
\centering
\small
\scriptsize
\caption{Per-benchmark Accuracy (\%) for vision--language models. Best value in each row in bold. All baselines in this group are pretrained with paired image--text supervision.}
\label{tab:app-acc-vlm}
\begin{tabular}{llccc>{\columncolor{radeobg}}c}
\toprule
Modality & Dataset & BioMedCLIP & PubMedCLIP & MedSigLIP & RADEO \\
\midrule
\multirow{2}{*}{X-Ray} & Chest X-ray8 & 93.58\textcolor{errorgreen}{\tiny{$\pm$0.08}} & 94.70\textcolor{errorgreen}{\tiny{$\pm$0.02}} & \textbf{94.76}\textcolor{errorgreen}{\tiny{$\pm$0.04}} & 94.55\textcolor{errorgreen}{\tiny{$\pm$0.06}} \\
 & RSNA-Pneumonia & 75.75\textcolor{errorgreen}{\tiny{$\pm$6.49}} & 81.86\textcolor{errorgreen}{\tiny{$\pm$0.53}} & \textbf{84.16}\textcolor{errorgreen}{\tiny{$\pm$0.46}} & 82.84\textcolor{errorgreen}{\tiny{$\pm$0.12}} \\
\midrule
\multirow{4}{*}{Microscopy} & Acevedo & 95.91\textcolor{errorgreen}{\tiny{$\pm$0.99}} & 94.71\textcolor{errorgreen}{\tiny{$\pm$1.20}} & 96.70\textcolor{errorgreen}{\tiny{$\pm$0.08}} & \textbf{97.72}\textcolor{errorgreen}{\tiny{$\pm$0.27}} \\
 & BBBC051 & 53.26\textcolor{errorgreen}{\tiny{$\pm$4.38}} & 55.48\textcolor{errorgreen}{\tiny{$\pm$1.12}} & 58.68\textcolor{errorgreen}{\tiny{$\pm$0.24}} & \textbf{59.68}\textcolor{errorgreen}{\tiny{$\pm$1.58}} \\
 & NCT-CRC-HE-100K & 96.27\textcolor{errorgreen}{\tiny{$\pm$0.50}} & 95.19\textcolor{errorgreen}{\tiny{$\pm$0.49}} & \textbf{98.18}\textcolor{errorgreen}{\tiny{$\pm$0.07}} & 96.99\textcolor{errorgreen}{\tiny{$\pm$0.43}} \\
 & LC25000 & 98.05\textcolor{errorgreen}{\tiny{$\pm$0.78}} & 97.15\textcolor{errorgreen}{\tiny{$\pm$0.67}} & \textbf{99.15}\textcolor{errorgreen}{\tiny{$\pm$0.28}} & 98.80\textcolor{errorgreen}{\tiny{$\pm$0.59}} \\
\midrule
\multirow{2}{*}{CT} & LiTS & 74.79\textcolor{errorgreen}{\tiny{$\pm$0.60}} & \textbf{78.51}\textcolor{errorgreen}{\tiny{$\pm$1.33}} & 73.95\textcolor{errorgreen}{\tiny{$\pm$0.45}} & 76.50\textcolor{errorgreen}{\tiny{$\pm$0.76}} \\
\bottomrule
\end{tabular}
\end{table}

\begin{table}[htbp]
\centering
\small
\scriptsize
\caption{Per-benchmark Accuracy (\%) for single-modality vision foundation models. Best value in each row in bold. Each baseline was pretrained on a single domain: Rad-DINO on X-rays, EndoViT on endoscopy, OpenMidnight on microscopy, and MRI-CORE on MRI.}
\label{tab:app-acc-spec}
\begin{tabular}{llcccc>{\columncolor{radeobg}}c}
\toprule
Modality & Dataset & Rad-DINO & EndoViT & OpenMidnight & MRI-CORE & RADEO \\
\midrule
\multirow{2}{*}{X-Ray} & Chest X-ray8 & 94.51\textcolor{errorgreen}{\tiny{$\pm$0.07}} & \textbf{94.74}\textcolor{errorgreen}{\tiny{$\pm$0.00}} & 94.60\textcolor{errorgreen}{\tiny{$\pm$0.07}} & 94.41\textcolor{errorgreen}{\tiny{$\pm$0.24}} & 94.55\textcolor{errorgreen}{\tiny{$\pm$0.06}} \\
 & RSNA-Pneumonia & \textbf{83.31}\textcolor{errorgreen}{\tiny{$\pm$0.20}} & 79.21\textcolor{errorgreen}{\tiny{$\pm$1.23}} & 82.64\textcolor{errorgreen}{\tiny{$\pm$0.81}} & 82.48\textcolor{errorgreen}{\tiny{$\pm$0.23}} & 82.84\textcolor{errorgreen}{\tiny{$\pm$0.12}} \\
\midrule
\multirow{4}{*}{Microscopy} & Acevedo & 89.76\textcolor{errorgreen}{\tiny{$\pm$0.25}} & 83.04\textcolor{errorgreen}{\tiny{$\pm$0.90}} & 97.19\textcolor{errorgreen}{\tiny{$\pm$0.30}} & 95.27\textcolor{errorgreen}{\tiny{$\pm$0.23}} & \textbf{97.72}\textcolor{errorgreen}{\tiny{$\pm$0.27}} \\
 & BBBC051 & 54.37\textcolor{errorgreen}{\tiny{$\pm$0.01}} & 50.73\textcolor{errorgreen}{\tiny{$\pm$0.26}} & 56.43\textcolor{errorgreen}{\tiny{$\pm$1.38}} & 54.42\textcolor{errorgreen}{\tiny{$\pm$1.62}} & \textbf{59.68}\textcolor{errorgreen}{\tiny{$\pm$1.58}} \\
 & NCT-CRC-HE-100K & 86.27\textcolor{errorgreen}{\tiny{$\pm$0.52}} & 86.61\textcolor{errorgreen}{\tiny{$\pm$0.99}} & \textbf{99.27}\textcolor{errorgreen}{\tiny{$\pm$0.08}} & 93.73\textcolor{errorgreen}{\tiny{$\pm$0.43}} & 96.99\textcolor{errorgreen}{\tiny{$\pm$0.43}} \\
 & LC25000 & 95.12\textcolor{errorgreen}{\tiny{$\pm$0.28}} & 94.37\textcolor{errorgreen}{\tiny{$\pm$0.74}} & \textbf{99.93}\textcolor{errorgreen}{\tiny{$\pm$0.05}} & 97.52\textcolor{errorgreen}{\tiny{$\pm$0.66}} & 98.80\textcolor{errorgreen}{\tiny{$\pm$0.59}} \\
\bottomrule
\end{tabular}
\end{table}

\begin{table}[htbp]
\centering
\small
\scriptsize
\caption{Per-benchmark Accuracy (\%) for multi-modality and general-purpose vision foundation models. Best value in each row in bold. IN-ViT denotes the ImageNet-supervised ViT-B/16 encoder.}
\label{tab:app-acc-gen}
\begin{tabular}{llccc>{\columncolor{radeobg}}c}
\toprule
Modality & Dataset & IN-ViT & BioVFM & OmniRad & RADEO \\
\midrule
\multirow{2}{*}{X-Ray} & Chest X-ray8 & 94.43\textcolor{errorgreen}{\tiny{$\pm$0.08}} & 93.90\textcolor{errorgreen}{\tiny{$\pm$0.24}} & 94.14\textcolor{errorgreen}{\tiny{$\pm$0.33}} & \textbf{94.55}\textcolor{errorgreen}{\tiny{$\pm$0.06}} \\
 & RSNA-Pneumonia & 81.84\textcolor{errorgreen}{\tiny{$\pm$0.38}} & 82.64\textcolor{errorgreen}{\tiny{$\pm$0.20}} & 82.17\textcolor{errorgreen}{\tiny{$\pm$0.92}} & \textbf{82.84}\textcolor{errorgreen}{\tiny{$\pm$0.12}} \\
\midrule
\multirow{4}{*}{Microscopy} & Acevedo & 94.88\textcolor{errorgreen}{\tiny{$\pm$0.82}} & 94.24\textcolor{errorgreen}{\tiny{$\pm$0.86}} & 95.01\textcolor{errorgreen}{\tiny{$\pm$1.21}} & \textbf{97.72}\textcolor{errorgreen}{\tiny{$\pm$0.27}} \\
 & BBBC051 & 55.73\textcolor{errorgreen}{\tiny{$\pm$0.13}} & 56.03\textcolor{errorgreen}{\tiny{$\pm$2.27}} & 57.97\textcolor{errorgreen}{\tiny{$\pm$1.07}} & \textbf{59.68}\textcolor{errorgreen}{\tiny{$\pm$1.58}} \\
 & NCT-CRC-HE-100K & 95.55\textcolor{errorgreen}{\tiny{$\pm$0.45}} & \textbf{97.53}\textcolor{errorgreen}{\tiny{$\pm$0.12}} & 95.33\textcolor{errorgreen}{\tiny{$\pm$0.27}} & 96.99\textcolor{errorgreen}{\tiny{$\pm$0.43}} \\
 & LC25000 & 98.24\textcolor{errorgreen}{\tiny{$\pm$0.52}} & \textbf{99.07}\textcolor{errorgreen}{\tiny{$\pm$0.41}} & 96.72\textcolor{errorgreen}{\tiny{$\pm$1.06}} & 98.80\textcolor{errorgreen}{\tiny{$\pm$0.59}} \\
\midrule
\multirow{2}{*}{CT} & LiTS & \textbf{77.05}\textcolor{errorgreen}{\tiny{$\pm$1.01}} & 68.81\textcolor{errorgreen}{\tiny{$\pm$2.09}} & 76.18\textcolor{errorgreen}{\tiny{$\pm$0.65}} & 76.50\textcolor{errorgreen}{\tiny{$\pm$0.76}} \\
\bottomrule
\end{tabular}
\end{table}

\begin{table}[htbp]
\centering
\small
\scriptsize
\caption{Per-benchmark AUC (\%) for vision--language models. Best value in each row in bold. All baselines in this group are pretrained with paired image--text supervision.}
\label{tab:app-auc-vlm}
\begin{tabular}{llccc>{\columncolor{radeobg}}c}
\toprule
Modality & Dataset & BioMedCLIP & PubMedCLIP & MedSigLIP & RADEO \\
\midrule
\multirow{2}{*}{X-Ray} & Chest X-ray8 & 72.96\textcolor{errorgreen}{\tiny{$\pm$0.11}} & 74.30\textcolor{errorgreen}{\tiny{$\pm$0.30}} & \textbf{82.19}\textcolor{errorgreen}{\tiny{$\pm$0.03}} & 75.39\textcolor{errorgreen}{\tiny{$\pm$0.60}} \\
 & RSNA-Pneumonia & 86.35\textcolor{errorgreen}{\tiny{$\pm$0.55}} & 84.57\textcolor{errorgreen}{\tiny{$\pm$0.09}} & \textbf{89.28}\textcolor{errorgreen}{\tiny{$\pm$0.05}} & 86.48\textcolor{errorgreen}{\tiny{$\pm$0.45}} \\
\midrule
\multirow{4}{*}{Microscopy} & Acevedo & 99.86\textcolor{errorgreen}{\tiny{$\pm$0.02}} & 99.78\textcolor{errorgreen}{\tiny{$\pm$0.03}} & 99.91\textcolor{errorgreen}{\tiny{$\pm$0.01}} & \textbf{99.92}\textcolor{errorgreen}{\tiny{$\pm$0.01}} \\
 & BBBC051 & 86.52\textcolor{errorgreen}{\tiny{$\pm$0.25}} & 87.50\textcolor{errorgreen}{\tiny{$\pm$0.06}} & 88.45\textcolor{errorgreen}{\tiny{$\pm$0.07}} & \textbf{89.96}\textcolor{errorgreen}{\tiny{$\pm$0.14}} \\
 & NCT-CRC-HE-100K & 99.80\textcolor{errorgreen}{\tiny{$\pm$0.01}} & 99.73\textcolor{errorgreen}{\tiny{$\pm$0.01}} & \textbf{99.84}\textcolor{errorgreen}{\tiny{$\pm$0.00}} & 99.79\textcolor{errorgreen}{\tiny{$\pm$0.01}} \\
 & LC25000 & 99.97\textcolor{errorgreen}{\tiny{$\pm$0.01}} & 99.94\textcolor{errorgreen}{\tiny{$\pm$0.01}} & 99.99\textcolor{errorgreen}{\tiny{$\pm$0.00}} & \textbf{100.00}\textcolor{errorgreen}{\tiny{$\pm$0.00}} \\
\midrule
\multirow{2}{*}{CT} & LiTS & 97.56\textcolor{errorgreen}{\tiny{$\pm$0.13}} & \textbf{97.99}\textcolor{errorgreen}{\tiny{$\pm$0.07}} & 97.53\textcolor{errorgreen}{\tiny{$\pm$0.01}} & 97.58\textcolor{errorgreen}{\tiny{$\pm$0.06}} \\
\bottomrule
\end{tabular}
\end{table}

\begin{table}[htbp]
\centering
\small
\scriptsize
\caption{Per-benchmark AUC (\%) for single-modality vision foundation models. Best value in each row in bold. Each baseline was pretrained on a single domain: Rad-DINO on X-rays, EndoViT on endoscopy, OpenMidnight on microscopy, and MRI-CORE on MRI.}
\label{tab:app-auc-spec}
\begin{tabular}{llcccc>{\columncolor{radeobg}}c}
\toprule
Modality & Dataset & Rad-DINO & EndoViT & OpenMidnight & MRI-CORE & RADEO \\
\midrule
\multirow{2}{*}{X-Ray} & Chest X-ray8 & \textbf{79.97}\textcolor{errorgreen}{\tiny{$\pm$0.05}} & 69.87\textcolor{errorgreen}{\tiny{$\pm$0.27}} & 75.18\textcolor{errorgreen}{\tiny{$\pm$0.15}} & 73.93\textcolor{errorgreen}{\tiny{$\pm$0.67}} & 75.39\textcolor{errorgreen}{\tiny{$\pm$0.60}} \\
 & RSNA-Pneumonia & \textbf{87.51}\textcolor{errorgreen}{\tiny{$\pm$0.30}} & 81.33\textcolor{errorgreen}{\tiny{$\pm$0.15}} & 85.36\textcolor{errorgreen}{\tiny{$\pm$0.23}} & 85.19\textcolor{errorgreen}{\tiny{$\pm$0.29}} & 86.48\textcolor{errorgreen}{\tiny{$\pm$0.45}} \\
\midrule
\multirow{4}{*}{Microscopy} & Acevedo & 99.25\textcolor{errorgreen}{\tiny{$\pm$0.05}} & 97.83\textcolor{errorgreen}{\tiny{$\pm$0.08}} & 99.89\textcolor{errorgreen}{\tiny{$\pm$0.01}} & 99.82\textcolor{errorgreen}{\tiny{$\pm$0.00}} & \textbf{99.92}\textcolor{errorgreen}{\tiny{$\pm$0.01}} \\
 & BBBC051 & 87.01\textcolor{errorgreen}{\tiny{$\pm$0.01}} & 84.08\textcolor{errorgreen}{\tiny{$\pm$0.16}} & 88.50\textcolor{errorgreen}{\tiny{$\pm$0.09}} & 87.04\textcolor{errorgreen}{\tiny{$\pm$0.23}} & \textbf{89.96}\textcolor{errorgreen}{\tiny{$\pm$0.14}} \\
 & NCT-CRC-HE-100K & 98.74\textcolor{errorgreen}{\tiny{$\pm$0.02}} & 98.97\textcolor{errorgreen}{\tiny{$\pm$0.11}} & \textbf{99.89}\textcolor{errorgreen}{\tiny{$\pm$0.01}} & 99.62\textcolor{errorgreen}{\tiny{$\pm$0.03}} & 99.79\textcolor{errorgreen}{\tiny{$\pm$0.01}} \\
 & LC25000 & 99.74\textcolor{errorgreen}{\tiny{$\pm$0.00}} & 99.77\textcolor{errorgreen}{\tiny{$\pm$0.01}} & \textbf{100.00}\textcolor{errorgreen}{\tiny{$\pm$0.00}} & 99.94\textcolor{errorgreen}{\tiny{$\pm$0.00}} & 100.00\textcolor{errorgreen}{\tiny{$\pm$0.00}} \\
\bottomrule
\end{tabular}
\end{table}

\begin{table}[htbp]
\centering
\small
\scriptsize
\caption{Per-benchmark AUC (\%) for multi-modality and general-purpose vision foundation models. Best value in each row in bold. IN-ViT denotes the ImageNet-supervised ViT-B/16 encoder.}
\label{tab:app-auc-gen}
\begin{tabular}{llccc>{\columncolor{radeobg}}c}
\toprule
Modality & Dataset & IN-ViT & BioVFM & OmniRad & RADEO \\
\midrule
\multirow{2}{*}{X-Ray} & Chest X-ray8 & 71.63\textcolor{errorgreen}{\tiny{$\pm$0.78}} & 73.44\textcolor{errorgreen}{\tiny{$\pm$0.42}} & \textbf{76.56}\textcolor{errorgreen}{\tiny{$\pm$0.17}} & 75.39\textcolor{errorgreen}{\tiny{$\pm$0.60}} \\
 & RSNA-Pneumonia & 83.87\textcolor{errorgreen}{\tiny{$\pm$0.26}} & 85.83\textcolor{errorgreen}{\tiny{$\pm$0.18}} & 85.22\textcolor{errorgreen}{\tiny{$\pm$0.17}} & \textbf{86.48}\textcolor{errorgreen}{\tiny{$\pm$0.45}} \\
\midrule
\multirow{4}{*}{Microscopy} & Acevedo & 99.76\textcolor{errorgreen}{\tiny{$\pm$0.04}} & 99.77\textcolor{errorgreen}{\tiny{$\pm$0.04}} & 99.80\textcolor{errorgreen}{\tiny{$\pm$0.03}} & \textbf{99.92}\textcolor{errorgreen}{\tiny{$\pm$0.01}} \\
 & BBBC051 & 86.62\textcolor{errorgreen}{\tiny{$\pm$0.11}} & 88.15\textcolor{errorgreen}{\tiny{$\pm$0.02}} & 88.77\textcolor{errorgreen}{\tiny{$\pm$0.36}} & \textbf{89.96}\textcolor{errorgreen}{\tiny{$\pm$0.14}} \\
 & NCT-CRC-HE-100K & 99.73\textcolor{errorgreen}{\tiny{$\pm$0.03}} & \textbf{99.81}\textcolor{errorgreen}{\tiny{$\pm$0.01}} & 99.68\textcolor{errorgreen}{\tiny{$\pm$0.04}} & 99.79\textcolor{errorgreen}{\tiny{$\pm$0.01}} \\
 & LC25000 & 99.96\textcolor{errorgreen}{\tiny{$\pm$0.00}} & 99.99\textcolor{errorgreen}{\tiny{$\pm$0.00}} & 99.96\textcolor{errorgreen}{\tiny{$\pm$0.00}} & \textbf{100.00}\textcolor{errorgreen}{\tiny{$\pm$0.00}} \\
\midrule
\multirow{2}{*}{CT} & LiTS & 97.62\textcolor{errorgreen}{\tiny{$\pm$0.10}} & 96.81\textcolor{errorgreen}{\tiny{$\pm$0.16}} & \textbf{97.82}\textcolor{errorgreen}{\tiny{$\pm$0.08}} & 97.58\textcolor{errorgreen}{\tiny{$\pm$0.06}} \\
\bottomrule
\end{tabular}
\end{table}

\begin{table}[htbp]
\centering
\small
\scriptsize
\caption{Multi-instance learning evaluation: AUC (\%). Best value in each column in bold. For LC25000 we average out performance across lung and colon.}
\label{tab:mil_auc}
\begin{tabular}{lccccc}
\toprule
Model & UCSB-Breast Cancer & UCSF-PDGM & RSNA IHD & LC25000 & Avg. \\
\midrule
BioVFM & 91.03\textcolor{errorgreen}{\tiny{$\pm$7.38}} & 93.38\textcolor{errorgreen}{\tiny{$\pm$3.78}} & \textbf{94.73}\textcolor{errorgreen}{\tiny{$\pm$0.27}} & \textbf{99.89}\textcolor{errorgreen}{\tiny{$\pm$0.01}} & 94.76 \\
IN-ViT & 96.00\textcolor{errorgreen}{\tiny{$\pm$6.46}} & 91.76\textcolor{errorgreen}{\tiny{$\pm$4.22}} & 91.56\textcolor{errorgreen}{\tiny{$\pm$0.44}} & 99.32\textcolor{errorgreen}{\tiny{$\pm$0.06}} & 94.66 \\
OmniRad & \textbf{97.33}\textcolor{errorgreen}{\tiny{$\pm$5.33}} & 91.72\textcolor{errorgreen}{\tiny{$\pm$4.28}} & 89.64\textcolor{errorgreen}{\tiny{$\pm$0.42}} & 99.70\textcolor{errorgreen}{\tiny{$\pm$0.04}} & 94.60 \\
MRI-CORE & 90.46\textcolor{errorgreen}{\tiny{$\pm$7.87}} & 92.29\textcolor{errorgreen}{\tiny{$\pm$4.84}} & 92.55\textcolor{errorgreen}{\tiny{$\pm$0.48}} & 98.12\textcolor{errorgreen}{\tiny{$\pm$0.13}} & 93.36 \\
PubMedCLIP & 89.19\textcolor{errorgreen}{\tiny{$\pm$10.45}} & 92.59\textcolor{errorgreen}{\tiny{$\pm$2.55}} & 90.68\textcolor{errorgreen}{\tiny{$\pm$0.49}} & 98.37\textcolor{errorgreen}{\tiny{$\pm$0.11}} & 92.71 \\
MedSigLIP & 86.73\textcolor{errorgreen}{\tiny{$\pm$8.41}} & \textbf{94.53}\textcolor{errorgreen}{\tiny{$\pm$2.68}} & 91.73\textcolor{errorgreen}{\tiny{$\pm$0.22}} & 97.22\textcolor{errorgreen}{\tiny{$\pm$0.17}} & 92.55 \\
Rad-DINO & 83.87\textcolor{errorgreen}{\tiny{$\pm$14.86}} & 87.38\textcolor{errorgreen}{\tiny{$\pm$4.73}} & 90.55\textcolor{errorgreen}{\tiny{$\pm$0.64}} & 95.08\textcolor{errorgreen}{\tiny{$\pm$0.23}} & 89.22 \\
\bottomrule
\end{tabular}
\end{table}

\begin{table*}[htbp]
\centering
\scriptsize
\setlength{\tabcolsep}{3pt}
\caption{Per-task AUC (\%) on the Houston-Methodist external CT dataset (1/2).}
\label{tab:med-embed-nuclear_perfusion_ct-a}
\begin{tabular}{l*{7}{c}}
\toprule
Model & \rotatebox{70}{Sex} & \rotatebox{70}{CAC $\geq$ 400} & \rotatebox{70}{CAC $\geq$ 100} & \rotatebox{70}{CAC $>$ 0} & \rotatebox{70}{AV calcification} & \rotatebox{70}{Thoracic aorta calc.} & \rotatebox{70}{Emphysema} \\
\midrule

\rowcolor{radeobg}
\textbf{RADEO}
& \textbf{99.90}\textcolor{errorgreen}{\tiny{$\pm$0.00}} & \textbf{97.10}\textcolor{errorgreen}{\tiny{$\pm$0.20}} & \textbf{94.40}\textcolor{errorgreen}{\tiny{$\pm$0.20}} & \textbf{85.60}\textcolor{errorgreen}{\tiny{$\pm$0.20}}
& \textbf{86.20}\textcolor{errorgreen}{\tiny{$\pm$1.10}} & \textbf{76.60}\textcolor{errorgreen}{\tiny{$\pm$2.80}} & 65.90\textcolor{errorgreen}{\tiny{$\pm$12.20}} \\

BioVFM
& \textbf{99.90}\textcolor{errorgreen}{\tiny{$\pm$0.00}} & 92.70\textcolor{errorgreen}{\tiny{$\pm$1.20}} & 92.50\textcolor{errorgreen}{\tiny{$\pm$0.50}} & 82.00\textcolor{errorgreen}{\tiny{$\pm$2.00}}
& 69.40\textcolor{errorgreen}{\tiny{$\pm$2.40}} & 61.80\textcolor{errorgreen}{\tiny{$\pm$3.70}} & 68.20\textcolor{errorgreen}{\tiny{$\pm$9.60}} \\

PubMedCLIP
& 99.60\textcolor{errorgreen}{\tiny{$\pm$0.00}} & 81.20\textcolor{errorgreen}{\tiny{$\pm$0.60}} & 76.60\textcolor{errorgreen}{\tiny{$\pm$0.50}} & 74.60\textcolor{errorgreen}{\tiny{$\pm$0.20}}
& 68.70\textcolor{errorgreen}{\tiny{$\pm$1.00}} & 71.30\textcolor{errorgreen}{\tiny{$\pm$2.60}} & 60.70\textcolor{errorgreen}{\tiny{$\pm$1.80}} \\

MedSigLIP
& \textbf{99.90}\textcolor{errorgreen}{\tiny{$\pm$0.00}} & 89.30\textcolor{errorgreen}{\tiny{$\pm$1.80}} & 87.20\textcolor{errorgreen}{\tiny{$\pm$0.60}} & 78.60\textcolor{errorgreen}{\tiny{$\pm$0.10}}
& 73.60\textcolor{errorgreen}{\tiny{$\pm$0.20}} & 72.40\textcolor{errorgreen}{\tiny{$\pm$2.50}} & 70.10\textcolor{errorgreen}{\tiny{$\pm$4.50}} \\
\bottomrule
\end{tabular}
\end{table*}

\begin{table*}[htbp]
\centering
\scriptsize
\setlength{\tabcolsep}{3pt}
\caption{Per-task AUC (\%) on the Houston-Methodist external CT dataset (2/2).}
\label{tab:med-embed-nuclear_perfusion_ct-b}
\begin{tabular}{l*{5}{c}>{\columncolor{avgbg}}c}
\toprule
Model & \rotatebox{70}{Heart failure} & \rotatebox{70}{Revascularization} & \rotatebox{70}{Incident diabetes} & \rotatebox{70}{Incident AF} & \rotatebox{70}{Incident HF} & \rotatebox{70}{\textbf{Dataset Mean}} \\
\midrule

\rowcolor{radeobg}
\textbf{RADEO}
& \textbf{72.20}\textcolor{errorgreen}{\tiny{$\pm$0.50}}
& 77.00\textcolor{errorgreen}{\tiny{$\pm$2.80}}
& \textbf{78.50}\textcolor{errorgreen}{\tiny{$\pm$0.70}}
& \textbf{69.10}\textcolor{errorgreen}{\tiny{$\pm$1.10}}
& 73.80\textcolor{errorgreen}{\tiny{$\pm$1.40}}
& \textbf{81.40} \\

BioVFM
& 71.80\textcolor{errorgreen}{\tiny{$\pm$0.50}}
& 73.30\textcolor{errorgreen}{\tiny{$\pm$12.30}}
& 78.40\textcolor{errorgreen}{\tiny{$\pm$0.80}}
& 66.90\textcolor{errorgreen}{\tiny{$\pm$1.80}}
& 71.30\textcolor{errorgreen}{\tiny{$\pm$3.10}}
& 77.30 \\

PubMedCLIP
& 67.50\textcolor{errorgreen}{\tiny{$\pm$0.80}}
& 69.10\textcolor{errorgreen}{\tiny{$\pm$2.40}}
& 73.80\textcolor{errorgreen}{\tiny{$\pm$1.10}}
& 66.10\textcolor{errorgreen}{\tiny{$\pm$1.40}}
& 69.10\textcolor{errorgreen}{\tiny{$\pm$0.60}}
& 73.20 \\

MedSigLIP
& 70.50\textcolor{errorgreen}{\tiny{$\pm$0.30}}
& 79.50\textcolor{errorgreen}{\tiny{$\pm$0.10}}
& 76.50\textcolor{errorgreen}{\tiny{$\pm$0.20}}
& \textbf{69.10}\textcolor{errorgreen}{\tiny{$\pm$0.40}}
& 67.50\textcolor{errorgreen}{\tiny{$\pm$0.90}}
& 77.90 \\

OmniRad
& 65.30\textcolor{errorgreen}{\tiny{$\pm$1.00}}
& 70.10\textcolor{errorgreen}{\tiny{$\pm$12.70}}
& 76.20\textcolor{errorgreen}{\tiny{$\pm$0.40}}
& 68.10\textcolor{errorgreen}{\tiny{$\pm$3.00}}
& 68.90\textcolor{errorgreen}{\tiny{$\pm$1.30}}
& 72.80 \\

MRI-CORE
& 67.90\textcolor{errorgreen}{\tiny{$\pm$1.20}}
& 69.90\textcolor{errorgreen}{\tiny{$\pm$3.60}}
& 77.00\textcolor{errorgreen}{\tiny{$\pm$0.20}}
& 68.20\textcolor{errorgreen}{\tiny{$\pm$1.50}}
& 65.80\textcolor{errorgreen}{\tiny{$\pm$1.00}}
& 73.50 \\
\bottomrule
\end{tabular}
\end{table*}

\begin{table*}[htbp]
\centering
\scriptsize
\setlength{\tabcolsep}{3pt}
\caption{Per-task AUC (\%) on the Houston-Methodist external OCT dataset (1/2).}
\label{tab:med-embed-oct-a}
\begin{tabular}{l*{4}{c}}
\toprule
Model & \rotatebox{70}{Hypertensive retinopathy} & \rotatebox{70}{Diabetic retinopathy} & \rotatebox{70}{Macular degeneration} & \rotatebox{70}{Glaucoma} \\
\midrule

\rowcolor{radeobg}
\textbf{RADEO}
& 72.10\textcolor{errorgreen}{\tiny{$\pm$2.30}}
& 75.60\textcolor{errorgreen}{\tiny{$\pm$0.50}}
& 74.70\textcolor{errorgreen}{\tiny{$\pm$0.90}}
& 76.90\textcolor{errorgreen}{\tiny{$\pm$0.90}} \\

BioVFM
& 76.50\textcolor{errorgreen}{\tiny{$\pm$2.00}}
& 76.40\textcolor{errorgreen}{\tiny{$\pm$3.50}}
& \textbf{78.00}\textcolor{errorgreen}{\tiny{$\pm$1.00}}
& \textbf{77.30}\textcolor{errorgreen}{\tiny{$\pm$1.70}} \\

PubMedCLIP
& 60.30\textcolor{errorgreen}{\tiny{$\pm$7.20}}
& 69.30\textcolor{errorgreen}{\tiny{$\pm$1.80}}
& 72.50\textcolor{errorgreen}{\tiny{$\pm$1.00}}
& 75.40\textcolor{errorgreen}{\tiny{$\pm$0.40}} \\

MedSigLIP
& \textbf{79.80}\textcolor{errorgreen}{\tiny{$\pm$3.10}}
& 73.90\textcolor{errorgreen}{\tiny{$\pm$2.40}}
& 75.10\textcolor{errorgreen}{\tiny{$\pm$0.40}}
& 75.20\textcolor{errorgreen}{\tiny{$\pm$0.40}} \\

OmniRad
& 64.40\textcolor{errorgreen}{\tiny{$\pm$3.30}}
& 75.80\textcolor{errorgreen}{\tiny{$\pm$1.50}}
& 75.50\textcolor{errorgreen}{\tiny{$\pm$1.50}}
& 77.00\textcolor{errorgreen}{\tiny{$\pm$0.60}} \\

MRI-CORE
& 74.40\textcolor{errorgreen}{\tiny{$\pm$3.40}}
& 70.00\textcolor{errorgreen}{\tiny{$\pm$6.40}}
& 72.30\textcolor{errorgreen}{\tiny{$\pm$0.60}}
& 76.80\textcolor{errorgreen}{\tiny{$\pm$0.10}} \\

Rad-DINO
& 73.00\textcolor{errorgreen}{\tiny{$\pm$2.10}}
& 65.90\textcolor{errorgreen}{\tiny{$\pm$1.00}}
& 72.50\textcolor{errorgreen}{\tiny{$\pm$0.50}}
& 74.20\textcolor{errorgreen}{\tiny{$\pm$0.90}} \\
\bottomrule
\end{tabular}
\end{table*}

\begin{table*}[htbp]
\centering
\scriptsize
\setlength{\tabcolsep}{3pt}
\caption{Per-task AUC (\%) on the Houston-Methodist external OCT dataset (2/2).}
\label{tab:med-embed-oct-b}
\begin{tabular}{l*{3}{c}>{\columncolor{avgbg}}c}
\toprule
Model & \rotatebox{70}{Hypertension} & \rotatebox{70}{CKD} & \rotatebox{70}{Sex} & \rotatebox{70}{\textbf{Dataset Mean}} \\
\midrule

\rowcolor{radeobg}
\textbf{RADEO}
& \textbf{79.90}\textcolor{errorgreen}{\tiny{$\pm$1.40}}
& 71.90\textcolor{errorgreen}{\tiny{$\pm$1.20}}
& 73.30\textcolor{errorgreen}{\tiny{$\pm$0.90}}
& 74.90 \\

BioVFM
& 79.10\textcolor{errorgreen}{\tiny{$\pm$0.60}}
& \textbf{77.40}\textcolor{errorgreen}{\tiny{$\pm$0.80}}
& \textbf{74.50}\textcolor{errorgreen}{\tiny{$\pm$0.80}}
& \textbf{77.00} \\

PubMedCLIP
& 74.80\textcolor{errorgreen}{\tiny{$\pm$0.20}}
& 69.70\textcolor{errorgreen}{\tiny{$\pm$0.50}}
& 67.70\textcolor{errorgreen}{\tiny{$\pm$0.80}}
& 70.00 \\

MedSigLIP
& 79.00\textcolor{errorgreen}{\tiny{$\pm$0.50}}
& 75.50\textcolor{errorgreen}{\tiny{$\pm$0.50}}
& 70.00\textcolor{errorgreen}{\tiny{$\pm$0.10}}
& 75.50 \\

OmniRad
& 75.80\textcolor{errorgreen}{\tiny{$\pm$1.20}}
& 72.10\textcolor{errorgreen}{\tiny{$\pm$1.60}}
& 72.00\textcolor{errorgreen}{\tiny{$\pm$1.60}}
& 73.20 \\

MRI-CORE
& 76.80\textcolor{errorgreen}{\tiny{$\pm$0.60}}
& 74.40\textcolor{errorgreen}{\tiny{$\pm$2.70}}
& 69.80\textcolor{errorgreen}{\tiny{$\pm$1.20}}
& 73.50 \\

Rad-DINO
& 74.70\textcolor{errorgreen}{\tiny{$\pm$0.60}}
& 71.70\textcolor{errorgreen}{\tiny{$\pm$1.20}}
& 70.20\textcolor{errorgreen}{\tiny{$\pm$2.40}}
& 71.70 \\
\bottomrule
\end{tabular}
\end{table*}

\begin{table*}[htbp]
\centering
\scriptsize
\setlength{\tabcolsep}{3pt}
\caption{Per-task AUC (\%) on the Houston-Methodist external Fundus dataset (1/2).}
\label{tab:med-embed-fundus-a}
\begin{tabular}{l*{4}{c}}
\toprule
Model & \rotatebox{70}{Hypertensive retinopathy} & \rotatebox{70}{Diabetic retinopathy} & \rotatebox{70}{Macular degeneration} & \rotatebox{70}{Glaucoma} \\
\midrule

\rowcolor{radeobg}
\textbf{RADEO}
& \textbf{98.80}\textcolor{errorgreen}{\tiny{$\pm$0.10}}
& \textbf{98.20}\textcolor{errorgreen}{\tiny{$\pm$0.40}}
& 97.00\textcolor{errorgreen}{\tiny{$\pm$0.60}}
& \textbf{92.20}\textcolor{errorgreen}{\tiny{$\pm$1.20}} \\

BioVFM
& 94.80\textcolor{errorgreen}{\tiny{$\pm$0.50}}
& 97.50\textcolor{errorgreen}{\tiny{$\pm$1.60}}
& \textbf{97.50}\textcolor{errorgreen}{\tiny{$\pm$1.10}}
& 89.60\textcolor{errorgreen}{\tiny{$\pm$0.40}} \\

PubMedCLIP
& 94.20\textcolor{errorgreen}{\tiny{$\pm$1.30}}
& 93.80\textcolor{errorgreen}{\tiny{$\pm$1.20}}
& 87.00\textcolor{errorgreen}{\tiny{$\pm$0.50}}
& 82.10\textcolor{errorgreen}{\tiny{$\pm$0.20}} \\

MedSigLIP
& 97.00\textcolor{errorgreen}{\tiny{$\pm$0.80}}
& 97.40\textcolor{errorgreen}{\tiny{$\pm$0.80}}
& 92.20\textcolor{errorgreen}{\tiny{$\pm$0.70}}
& 88.50\textcolor{errorgreen}{\tiny{$\pm$0.20}} \\

OmniRad
& 91.20\textcolor{errorgreen}{\tiny{$\pm$4.30}}
& 95.70\textcolor{errorgreen}{\tiny{$\pm$0.80}}
& 92.30\textcolor{errorgreen}{\tiny{$\pm$0.80}}
& 82.20\textcolor{errorgreen}{\tiny{$\pm$1.20}} \\

MRI-CORE
& 90.10\textcolor{errorgreen}{\tiny{$\pm$1.80}}
& 95.80\textcolor{errorgreen}{\tiny{$\pm$0.20}}
& 94.30\textcolor{errorgreen}{\tiny{$\pm$1.00}}
& 86.50\textcolor{errorgreen}{\tiny{$\pm$0.90}} \\

Rad-DINO
& 89.60\textcolor{errorgreen}{\tiny{$\pm$2.50}}
& 95.20\textcolor{errorgreen}{\tiny{$\pm$0.40}}
& 92.50\textcolor{errorgreen}{\tiny{$\pm$1.60}}
& 77.60\textcolor{errorgreen}{\tiny{$\pm$1.60}} \\
\bottomrule
\end{tabular}
\end{table*}

\begin{table*}[htbp]
\centering
\scriptsize
\setlength{\tabcolsep}{3pt}
\caption{Per-task AUC (\%) on the Houston-Methodist external Fundus dataset (2/2).}
\label{tab:med-embed-fundus-b}
\begin{tabular}{l*{3}{c}>{\columncolor{avgbg}}c}
\toprule
Model & \rotatebox{70}{Hypertension} & \rotatebox{70}{CKD} & \rotatebox{70}{Sex} & \rotatebox{70}{\textbf{Dataset Mean}} \\
\midrule

\rowcolor{radeobg}
\textbf{RADEO}
& \textbf{89.60}\textcolor{errorgreen}{\tiny{$\pm$0.40}}
& \textbf{94.90}\textcolor{errorgreen}{\tiny{$\pm$0.60}}
& \textbf{91.60}\textcolor{errorgreen}{\tiny{$\pm$0.60}}
& \textbf{94.60} \\

BioVFM
& 87.70\textcolor{errorgreen}{\tiny{$\pm$1.00}}
& 93.30\textcolor{errorgreen}{\tiny{$\pm$0.60}}
& 89.90\textcolor{errorgreen}{\tiny{$\pm$0.70}}
& 92.90 \\

PubMedCLIP
& 80.90\textcolor{errorgreen}{\tiny{$\pm$0.50}}
& 83.10\textcolor{errorgreen}{\tiny{$\pm$1.90}}
& 78.80\textcolor{errorgreen}{\tiny{$\pm$0.50}}
& 85.70 \\

MedSigLIP
& 87.90\textcolor{errorgreen}{\tiny{$\pm$0.30}}
& 90.90\textcolor{errorgreen}{\tiny{$\pm$0.90}}
& 89.60\textcolor{errorgreen}{\tiny{$\pm$0.30}}
& 91.90 \\

OmniRad
& 81.40\textcolor{errorgreen}{\tiny{$\pm$0.60}}
& 87.90\textcolor{errorgreen}{\tiny{$\pm$1.20}}
& 80.60\textcolor{errorgreen}{\tiny{$\pm$0.60}}
& 87.30 \\

MRI-CORE
& 84.70\textcolor{errorgreen}{\tiny{$\pm$0.20}}
& 90.50\textcolor{errorgreen}{\tiny{$\pm$1.50}}
& 87.30\textcolor{errorgreen}{\tiny{$\pm$1.50}}
& 89.90 \\

Rad-DINO
& 78.70\textcolor{errorgreen}{\tiny{$\pm$0.60}}
& 88.40\textcolor{errorgreen}{\tiny{$\pm$0.70}}
& 83.10\textcolor{errorgreen}{\tiny{$\pm$0.60}}
& 86.40 \\
\bottomrule
\end{tabular}
\end{table*}

\begin{table}[htbp]
\centering
\scriptsize
\setlength{\tabcolsep}{3pt}
\caption{Average AUC (\%) on the three Houston-Methodist external datasets.}
\label{tab:external-summary}
\begin{tabular}{l*{3}{c}>{\columncolor{avgbg}}c}
\toprule
Model & OCT & Fundus & CT & \textbf{Average} \\
\midrule
\rowcolor{radeobg}
\textbf{RADEO}
& 74.90\textcolor{errorgreen}{\tiny{$\pm$2.90}} & \textbf{94.60}\textcolor{errorgreen}{\tiny{$\pm$3.60}} & \textbf{81.40}\textcolor{errorgreen}{\tiny{$\pm$11.20}} & \textbf{83.63} \\
BioVFM
& \textbf{77.00}\textcolor{errorgreen}{\tiny{$\pm$1.40}} & 92.90\textcolor{errorgreen}{\tiny{$\pm$3.90}} & 77.30\textcolor{errorgreen}{\tiny{$\pm$12.00}} & 82.40 \\
PubMedCLIP
& 70.00\textcolor{errorgreen}{\tiny{$\pm$5.10}} & 85.70\textcolor{errorgreen}{\tiny{$\pm$6.20}} & 73.20\textcolor{errorgreen}{\tiny{$\pm$9.90}} & 76.30 \\
MedSigLIP
& 75.50\textcolor{errorgreen}{\tiny{$\pm$3.30}} & 91.90\textcolor{errorgreen}{\tiny{$\pm$3.90}} & 77.90\textcolor{errorgreen}{\tiny{$\pm$9.80}} & 81.77 \\
OmniRad
& 73.20\textcolor{errorgreen}{\tiny{$\pm$4.30}} & 87.30\textcolor{errorgreen}{\tiny{$\pm$6.00}} & 72.80\textcolor{errorgreen}{\tiny{$\pm$11.90}} & 77.77 \\
MRI-CORE
& 73.50\textcolor{errorgreen}{\tiny{$\pm$2.90}} & 89.90\textcolor{errorgreen}{\tiny{$\pm$4.10}} & 73.50\textcolor{errorgreen}{\tiny{$\pm$12.50}} & 78.97 \\
Rad-DINO
& 71.70\textcolor{errorgreen}{\tiny{$\pm$3.00}} & 86.40\textcolor{errorgreen}{\tiny{$\pm$6.80}} & 73.60\textcolor{errorgreen}{\tiny{$\pm$13.30}} & 77.23 \\
\bottomrule
\end{tabular}
\end{table}

\begin{table}[htbp]
\centering
\scriptsize
\setlength{\tabcolsep}{3pt}
\caption{Average Accuracy (\%) on external Houston-Methodist Fundus \& OCT
datasets.}
\label{tab:radeo-sheet-modality-acc}
\begin{tabular}{l*{2}{c}>{\columncolor{avgbg}}c}
\toprule
Model & Fundus & OCT & \textbf{Average} \\
\midrule

\rowcolor{radeobg}
\textbf{RADEO}
& 91.30\textcolor{errorgreen}{\tiny{$\pm$6.80}} & 80.50\textcolor{errorgreen}{\tiny{$\pm$9.30}} & 85.90 \\

BioVFM
& \textbf{91.40}\textcolor{errorgreen}{\tiny{$\pm$6.80}} & 80.60\textcolor{errorgreen}{\tiny{$\pm$8.40}} & \textbf{86.00} \\

MedSigLIP
& 89.50\textcolor{errorgreen}{\tiny{$\pm$7.20}} & \textbf{80.90}\textcolor{errorgreen}{\tiny{$\pm$9.50}} & 85.20 \\

MRI-CORE
& 88.50\textcolor{errorgreen}{\tiny{$\pm$8.60}} & 79.40\textcolor{errorgreen}{\tiny{$\pm$9.90}} & 83.95 \\

RAD-DINO
& 86.50\textcolor{errorgreen}{\tiny{$\pm$10.30}} & 79.70\textcolor{errorgreen}{\tiny{$\pm$10.50}} & 83.10 \\

OpenMidnight
& 88.90\textcolor{errorgreen}{\tiny{$\pm$8.30}} & 78.70\textcolor{errorgreen}{\tiny{$\pm$10.60}} & 83.80 \\

PubMedCLIP
& 86.00\textcolor{errorgreen}{\tiny{$\pm$9.70}} & 79.60\textcolor{errorgreen}{\tiny{$\pm$10.60}} & 82.80 \\

ImageNet ViT-B/16
& 87.20\textcolor{errorgreen}{\tiny{$\pm$9.60}} & 78.70\textcolor{errorgreen}{\tiny{$\pm$11.30}} & 82.95 \\

OmniRad
& 86.30\textcolor{errorgreen}{\tiny{$\pm$10.50}} & 79.40\textcolor{errorgreen}{\tiny{$\pm$10.10}} & 82.85 \\

EndoViT
& 84.20\textcolor{errorgreen}{\tiny{$\pm$11.30}} & 79.40\textcolor{errorgreen}{\tiny{$\pm$10.90}} & 81.80 \\

BiomedCLIP
& 83.30\textcolor{errorgreen}{\tiny{$\pm$12.60}} & 77.60\textcolor{errorgreen}{\tiny{$\pm$11.70}} & 80.45 \\

\bottomrule
\end{tabular}
\end{table}

\newpage
\section{Data Scaling with RADEO}
\label{app:data-scaling}

\begin{table*}[htbp]
\centering
\scriptsize
\caption{Effect of pretraining corpus size on Accuracy and AUC (\%): RADEO trained on 1M versus 60M images. The best value for each metric on each dataset is shown in bold.}
\label{tab:scale-acc-auc}
\begin{tabular}{llc>{\columncolor{radeobg}}cc>{\columncolor{radeobg}}c}
\toprule
\multirow{2}{*}{Modality} & \multirow{2}{*}{Dataset}
& \multicolumn{2}{c}{Accuracy (\%)}
& \multicolumn{2}{c}{AUC (\%)} \\
\cmidrule(lr){3-4} \cmidrule(lr){5-6}
& & 1M & 60M & 1M & 60M \\
\midrule
\multirow{2}{*}{X-Ray}
& Chest X-ray8
& 94.44\textcolor{errorgreen}{\tiny{$\pm$0.03}}
& \textbf{94.55}\textcolor{errorgreen}{\tiny{$\pm$0.06}}
& 73.56\textcolor{errorgreen}{\tiny{$\pm$0.28}}
& \textbf{75.39}\textcolor{errorgreen}{\tiny{$\pm$0.60}} \\
& RSNA-Pneumonia
& \textbf{82.94}\textcolor{errorgreen}{\tiny{$\pm$0.24}}
& 82.84\textcolor{errorgreen}{\tiny{$\pm$0.12}}
& 86.24\textcolor{errorgreen}{\tiny{$\pm$0.31}}
& \textbf{86.48}\textcolor{errorgreen}{\tiny{$\pm$0.45}} \\
\midrule
\multirow{4}{*}{Microscopy}
& Acevedo
& 97.37\textcolor{errorgreen}{\tiny{$\pm$0.63}}
& \textbf{97.72}\textcolor{errorgreen}{\tiny{$\pm$0.27}}
& 99.91\textcolor{errorgreen}{\tiny{$\pm$0.01}}
& \textbf{99.92}\textcolor{errorgreen}{\tiny{$\pm$0.01}} \\
& BBBC051
& 57.31\textcolor{errorgreen}{\tiny{$\pm$3.22}}
& \textbf{59.68}\textcolor{errorgreen}{\tiny{$\pm$1.58}}
& 89.43\textcolor{errorgreen}{\tiny{$\pm$0.21}}
& \textbf{89.96}\textcolor{errorgreen}{\tiny{$\pm$0.14}} \\
& NCT-CRC-HE-100K
& 95.69\textcolor{errorgreen}{\tiny{$\pm$0.84}}
& \textbf{96.99}\textcolor{errorgreen}{\tiny{$\pm$0.43}}
& 99.74\textcolor{errorgreen}{\tiny{$\pm$0.01}}
& \textbf{99.79}\textcolor{errorgreen}{\tiny{$\pm$0.01}} \\
& LC25000
& 98.77\textcolor{errorgreen}{\tiny{$\pm$0.65}}
& \textbf{98.80}\textcolor{errorgreen}{\tiny{$\pm$0.59}}
& \textbf{100.00}\textcolor{errorgreen}{\tiny{$\pm$0.00}}
& \textbf{100.00}\textcolor{errorgreen}{\tiny{$\pm$0.00}} \\
\bottomrule
\end{tabular}
\end{table*}

\newpage
\section{Modality Conditioning and Insights}
\label{app:modality}

\begin{table}[htbp]
\centering
\small
\scriptsize
\caption{We observe modality conditioning improves performance across tasks.}
\label{tab:cond-permod}
\begin{tabular}{llc>{\columncolor{radeobg}}c@{\hspace{1.6em}}c>{\columncolor{radeobg}}c}
\toprule
& & \multicolumn{2}{c}{Accuracy (\%)} & \multicolumn{2}{c}{AUC (\%)} \\
\cmidrule(lr){3-4}\cmidrule(lr){5-6}
Modality & Dataset & No Cond. & Cond. & No Cond. & Cond. \\
\midrule
CT & SARS-COV-2 & 88.87\textcolor{errorgreen}{\tiny{$\pm$1.18}} & \textbf{91.95}\textcolor{errorgreen}{\tiny{$\pm$1.41}} & 96.71\textcolor{errorgreen}{\tiny{$\pm$0.10}} & \textbf{97.71}\textcolor{errorgreen}{\tiny{$\pm$0.30}} \\
\midrule
MRI & OASIS & 80.45\textcolor{errorgreen}{\tiny{$\pm$0.57}} & \textbf{83.18}\textcolor{errorgreen}{\tiny{$\pm$0.34}} & 92.10\textcolor{errorgreen}{\tiny{$\pm$0.22}} & \textbf{94.43}\textcolor{errorgreen}{\tiny{$\pm$0.15}} \\
\midrule
X-Ray & RSNA & 81.58\textcolor{errorgreen}{\tiny{$\pm$1.45}} & \textbf{82.94}\textcolor{errorgreen}{\tiny{$\pm$0.24}} & \textbf{86.58}\textcolor{errorgreen}{\tiny{$\pm$0.53}} & 86.24\textcolor{errorgreen}{\tiny{$\pm$0.31}} \\
\midrule
Microscopy & LC25000 & 98.20\textcolor{errorgreen}{\tiny{$\pm$0.84}} & \textbf{98.77}\textcolor{errorgreen}{\tiny{$\pm$0.65}} & 99.99\textcolor{errorgreen}{\tiny{$\pm$0.00}} & \textbf{100.00}\textcolor{errorgreen}{\tiny{$\pm$0.00}} \\
\midrule
Dermoscopy & HAM10000 & \textbf{79.27}\textcolor{errorgreen}{\tiny{$\pm$0.10}} & 78.49\textcolor{errorgreen}{\tiny{$\pm$0.40}} & 94.83\textcolor{errorgreen}{\tiny{$\pm$0.09}} & \textbf{95.10}\textcolor{errorgreen}{\tiny{$\pm$0.10}} \\
\midrule
\rowcolor{avgbg} \multicolumn{2}{l}{\textbf{Average (5 benchmarks)}} & 85.67 & \textbf{87.07} & 94.04 & \textbf{94.70} \\
\bottomrule
\end{tabular}
\label{tab:c-vs-n}
\end{table}

\begin{figure}
    \centering
    \includegraphics[width=0.65\linewidth]{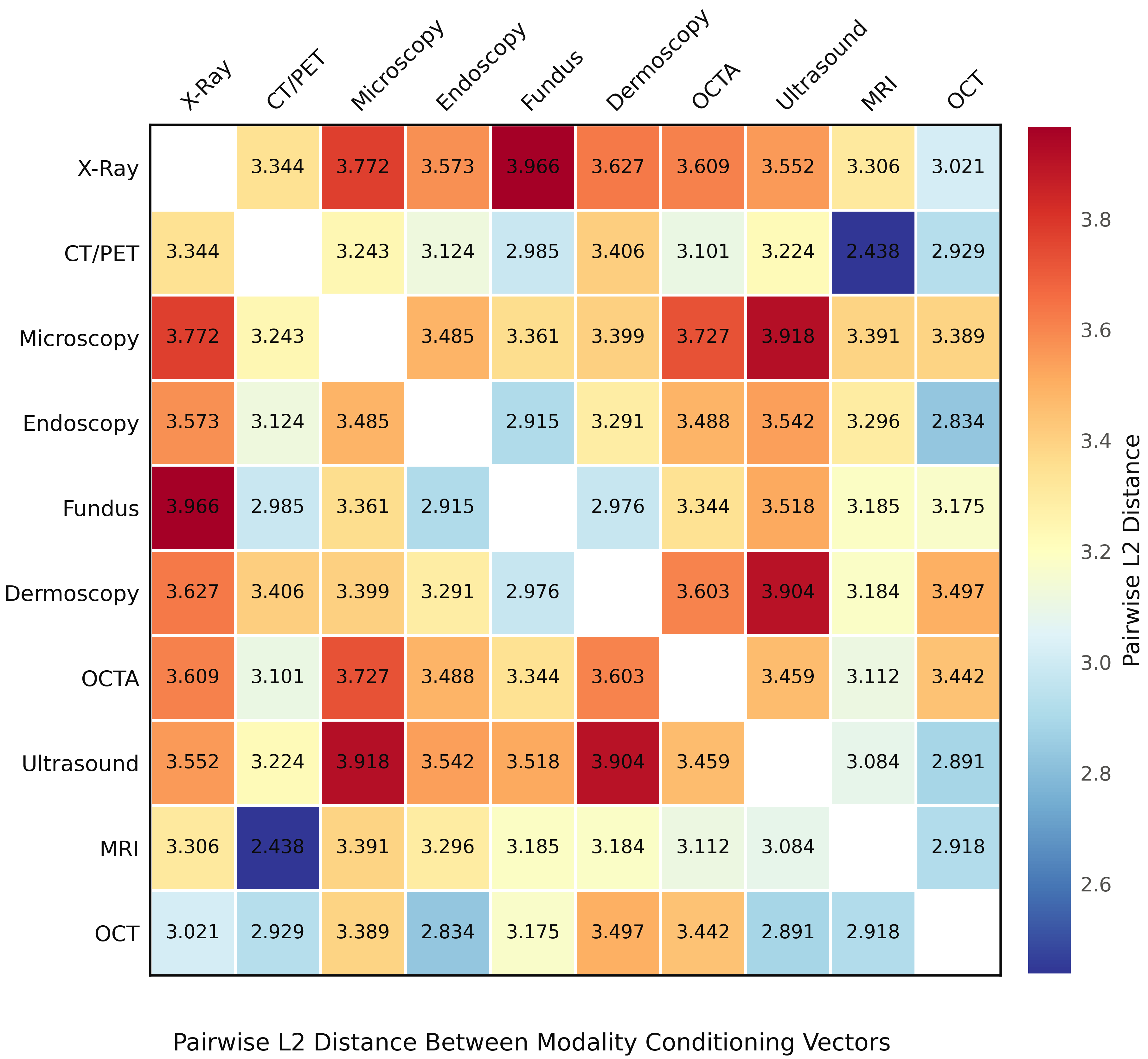}
    \caption{We visualize the $\ell_2$ distance between modality-conditioning vectors learned by the 1M-image RADEO model. Larger distances indicate greater separation between the learned modality representations.}
    \label{fig:matrix}
\end{figure}

\newpage
\section{Training Details and Hyperparameters}
\label{secA1}

Table~\ref{tab:hyp} summarizes the pretraining configuration used for RADEO.

\begin{table}[htbp]
\centering
\small
\caption{Pretraining hyperparameters for RADEO.}
\begin{tabular}{llll}
\toprule
Group & Parameter & Value \\
\midrule
\multirow{7}{*}{Architecture}
 & Backbone              & ViT-B/16 (conditioned), 98M parameters \\
 & Input resolution      & $224 \times 224$ \\
 & Patch embedding       & Conditioned (shared + per-modality) \\
 & Projection head       & 2-layer MLP, hidden 2048, output 256 \\
 & Projector conditioning & Conditioned (shared + per-modality) \\
\midrule
\multirow{5}{*}{Objective}
 & Loss                  & Contrastive loss (RGCL)\\
 & Temperature $\tau$    & Globally learnable (clipped, $\tau_{\min}{=}0.01$) \\
 & $\rho$                & 5.0 \\
\midrule
\multirow{7}{*}{Optimization}
 & Optimizer             & AdamW ($\beta_1{=}0.9$, $\beta_2{=}0.999$, $\epsilon{=}10^{-8}$) \\
 & Peak learning rate    & $6.4 \times 10^{-4}$ \\
 & LR scaling            & Square-root in batch size \\
 & Weight decay          & $1 \times 10^{-6}$ \\
\midrule
\multirow{7}{*}{Systems}
 & Hardware              & 64 $\times$ NVIDIA H200 (8 nodes $\times$ 8 GPUs) \\
 & Batch size            & 256 per device; 16{,}384 global \\
 & Precision             & bfloat16 mixed precision; TF32 enabled \\
 & Distributed backend   & NCCL \\
 & Compilation           & \texttt{torch.compile} \\
 & Data pipeline         & WebDataset, 4 workers per process \\
\bottomrule
\end{tabular}
\label{tab:hyp}
\end{table}

The \texttt{LinclsWrapper} shown in Figure \ref{fig:lincls-steps}  implements our linear probing protocol. The pretrained model is wrapped with a new linear classification head whose output dimension matches the downstream number of classes.
The original prediction head is removed and replaced with this randomly initialized linear layer.
All parameters of the pretrained backbone are frozen, so no backbone weights are updated during training. The \texttt{train()} method explicitly keeps the backbone in evaluation mode while allowing the linear head to switch between training and evaluation modes.
During the forward pass, inputs are passed through the frozen backbone and the trainable classification head.
This ensures that downstream performance measures the quality of the pretrained representation rather than adaptation of the encoder.

\begin{figure}[htbp]
\centering
\begin{lstlisting}[style=pystyle]
class LinclsWrapper(nn.Module):
    def __init__(self, model, num_classes, proj_name="head"):
        super(LinclsWrapper, self).__init__()
        self.model = model
        self.proj_name = proj_name

        if proj_name == "head":
            del self.model.head
            self.model.head = nn.Linear(self.model.embed_dim, num_classes)
            if hasattr(self.model, "head_is_conditioned"):
                self.model.head_is_conditioned = False
            requires_grad(self.model, False)
            requires_grad(self.model.head, True)
        else:
            raise ValueError(f"Unknown projection name: {proj_name}")

    def train(self, mode=True):
        self.model.eval()        # backbone stays in eval mode
        self.proj.train(mode)    # only the linear head trains
        return self

    def forward(self, *args, **kwargs):
        return self.model(*args, **kwargs)

    @property
    def proj(self):
        return getattr(self.model, self.proj_name)
\end{lstlisting}
\caption{Linear probing protocol.}
\label{fig:lincls-steps}
\end{figure}

\newpage
\section{Downstream Evaluation Datasets and Tasks}
\label{app:datasets}

\begin{table}[htbp]
\centering
\small
\scriptsize
\setlength{\tabcolsep}{5pt}
\caption{Downstream evaluation datasets for single-image classification. Entries marked $^{\ast}$ are evaluated through the MedMNIST v2 release~\citep{yang2023medmnist} at $224 \times 224$ resolution; we refer to each by its original name
throughout. For LiTS, we report performance averaged across the axial, sagittal, and coronal planes. $N$ denotes the number of images used.}
\label{tab:eval_datasets}
\begin{tabular}{lllrl}
\toprule
\rowcolor{avgbg}
\textbf{Dataset} & \textbf{Task} & \textbf{Task type} & \textbf{\textit{N}} & \textbf{Modality} \\
\midrule
Chest X-ray8$^{\ast}$~\citep{wang2017chestxray8}
    & Thoracic disease findings       & Multi-label  & 112{,}120 & X-Ray \\
RSNA-Pneumonia~\citep{shih2019rsna}
    & Pneumonia detection             & Binary       & 26{,}684  & X-Ray \\
Acevedo$^{\ast}$~\citep{acevedo2020blood}
    & Peripheral blood cell type      & Multi-class  & 17{,}092  & Microscopy \\
BBBC051$^{\ast}$~\citep{ljosa2012bbbc}
    & Kidney cortex cell type         & Multi-class  & 236{,}386 & Microscopy \\
NCT-CRC-HE-100K~\citep{kather2018100}
    & Colorectal tissue type          & Multi-class  & 25{,}000  & Microscopy \\
LC25000~\citep{borkowski2019lc25000}
    & Lung and colon tissue type      & Multi-class  & 25{,}000  & Microscopy \\
LiTS$^{\ast}$~\citep{bilic2023liver}
    & Abdominal organ identification  & Multi-class  & 107{,}624 & CT \\
SARS-COV-2~\citep{angelov2020explainable}
    & COVID-19 detection              & Binary       & 2{,}481   & CT \\
Brisc2025~\citep{fateh2026brisc}
    & Brain tumor type                & Multi-class  & 15{,}586  & MRI \\
OASIS~\citep{marcus2007open}
    & Dementia stage                  & Multi-class  & 86{,}437  & MRI \\
Kvasir-Capsule~\citep{smedsrud2021kvasir}
    & Gastrointestinal findings       & Multi-class  & 47{,}238  & Endoscopy \\
FitzPatrick17k~\citep{groh2021evaluating}
    & Skin condition                  & Multi-class  & 16{,}577  & Dermoscopy \\
HAM10000$^{\ast}$~\citep{tschandl2018ham10000}
    & Pigmented skin lesion type      & Multi-class  & 10{,}015  & Dermoscopy \\
AOD~\citep{aod2021}
    & Ocular disease                  & Multi-class  & 14{,}813  & Fundus \\
Fetal Plane~\citep{burgos2020evaluation}
    & Fetal anatomical plane          & Multi-class  & 12{,}400  & Ultrasound \\
OCT-C8~\citep{naren2021retinal}
    & Retinal disease                 & Multi-class  & 24{,}000  & OCT \\
\bottomrule
\end{tabular}
\end{table}

\begin{table}[htbp]
\centering
\small
\scriptsize
\setlength{\tabcolsep}{5pt}
\caption{Multi-instance evaluation datasets. $N$ denotes the number of images
(microscopy) or volumes (MRI, CT) used in our experiments.}
\label{tab:mil_datasets}
\begin{tabular}{llrll}
\toprule
\rowcolor{avgbg}
\textbf{Dataset} & \textbf{Task} & \textbf{$N$} & \textbf{Instances/bag} & \textbf{Modality} \\
\midrule
Breast Cancer Cell~\citep{gelasca2008}
  & Breast cancer malignancy & 58 & 672 & Microscopy \\
LC25000 (colon)~\citep{borkowski2019lc25000}
  & Colon tissue type & 10{,}000 & 144 & Microscopy \\
LC25000 (lung)~\citep{borkowski2019lc25000}
  & Lung tissue type & 15{,}000 & 144 & Microscopy \\
UCSF-PDGM~\citep{calabrese2022ucsfpdgm}
  & Glioma grade (II vs.\ IV) & 458 & 155 & MRI \\
RSNA IHD~\citep{flanders2020rsna}
  & Intracranial hemorrhage & 18{,}938 & 20--548 & CT \\
\bottomrule
\end{tabular}
\end{table}

\begingroup
\scriptsize
\setlength{\tabcolsep}{4pt}
\renewcommand{\arraystretch}{1.15}

\begin{longtable}{@{}
    >{\raggedright\arraybackslash}p{0.22\textwidth}
    >{\raggedright\arraybackslash}p{0.49\textwidth}
    >{\raggedleft\arraybackslash}p{0.07\textwidth}
    >{\raggedright\arraybackslash}p{0.13\textwidth}
    @{}}

\caption{Evaluation tasks for the Houston Methodist external datasets,
grouped by medical imaging modality. $N$ is the number of labelled CT volumes for the CT cohort and
the number of labelled images for the Fundus and OCT cohorts; it varies
across tasks because label availability differs.
\textit{Abbreviations:}
AF, atrial fibrillation;
AV, aortic valve;
CAC, coronary artery calcium;
CKD, chronic kidney disease;
CT, computed tomography;
EHR, electronic health record;
HF, heart failure;
OCT, optical coherence tomography.}
\label{tab:external_tasks}\\

\toprule
\rowcolor{avgbg}
\textbf{Task} & \textbf{Definition} & \textbf{$N$} & \textbf{Label Source} \\
\midrule
\endfirsthead

\multicolumn{4}{l}{\tablename~\thetable{} (continued)}\\
\toprule
\rowcolor{avgbg}
\textbf{Task} & \textbf{Definition} & \textbf{$N$} & \textbf{Label Source} \\
\midrule
\endhead

\midrule
\multicolumn{4}{r}{Continued on next page}\\
\endfoot

\bottomrule
\endlastfoot

\rowcolor{avgbg}
\multicolumn{4}{@{}l}{\textbf{CT}}\\*
\addlinespace[2pt]

CAC $>$ 0 &
Presence of coronary artery calcification, defined as a reported CAC
score greater than zero. &
13,783 & CT report \\

CAC $\geq$ 100 &
Reported coronary artery calcium score of at least 100. &
13,438 & CT report \\

CAC $\geq$ 400 &
Reported coronary artery calcium score of at least 400. &
13,783 & CT report \\

AV calcification &
Presence of calcification involving the aortic valve on the index
CT examination. &
13,439 & CT report \\

Thoracic aorta calcification &
Presence of calcification involving the thoracic aorta on the index
CT examination. &
13,439 & CT report \\

Emphysema &
Presence of emphysematous lung changes on the index CT examination. &
13,439 & CT report \\

Revascularization &
Coronary revascularization by percutaneous coronary intervention or
coronary artery bypass grafting. &
14,069 & EHR \\

Incident HF &
New diagnosis of heart failure after the index imaging date. &
13,328 & EHR \\

Incident AF &
New diagnosis of atrial fibrillation after the index imaging date. &
13,439 & EHR \\

Incident diabetes &
New diagnosis of diabetes mellitus after the index imaging date. &
13,439 & EHR \\

Sex &
Sex as recorded in the electronic health record. &
14,065 & EHR \\

\addlinespace[4pt]
\rowcolor{avgbg}
\multicolumn{4}{@{}l}{\textbf{Fundus}}\\*
\addlinespace[2pt]

Diabetic retinopathy &
Presence of retinal disease attributed to diabetes at the index
evaluation. &
2,937 & Retinal report/EHR \\

Hypertensive retinopathy &
Presence of retinal vascular changes attributed to hypertension
at the index evaluation. &
2,937 & Retinal report/EHR \\

Glaucoma &
Documented diagnosis of glaucoma at the index evaluation. &
2,937 & Retinal report/EHR \\

Macular degeneration &
Documented degenerative disease of the macula at the index evaluation. &
2,937 & Retinal report/EHR \\

Hypertension &
Hypertension documented at or before the index imaging date. &
2,937 & EHR \\

CKD &
Chronic kidney disease documented at or before the index imaging date. &
2,937 & EHR \\

Sex &
Sex as recorded in the electronic health record. &
2,937 & EHR \\

\addlinespace[4pt]
\rowcolor{avgbg}
\multicolumn{4}{@{}l}{\textbf{OCT}}\\*
\addlinespace[2pt]

Diabetic retinopathy &
Presence of retinal disease attributed to diabetes at the index
evaluation. &
2,984 & Retinal report/EHR \\

Hypertensive retinopathy &
Presence of retinal vascular changes attributed to hypertension
at the index evaluation. &
2,984 & Retinal report/EHR \\

Glaucoma &
Documented diagnosis of glaucoma at the index evaluation. &
2,984 & Retinal report/EHR \\

Macular degeneration &
Documented degenerative disease of the macula at the index evaluation. &
2,984 & Retinal report/EHR \\

Hypertension &
Hypertension documented at or before the index imaging date. &
2,984 & EHR \\

CKD &
Chronic kidney disease documented at or before the index imaging date. &
2,984 & EHR \\

Sex &
Sex as recorded in the electronic health record. &
2,984 & EHR \\

\end{longtable}
\endgroup

\newpage
\section{Miscellaneous Discussion}
\label{app:miscl}
\begin{figure}[t]
    \centering
    \includegraphics[width=0.92\linewidth]{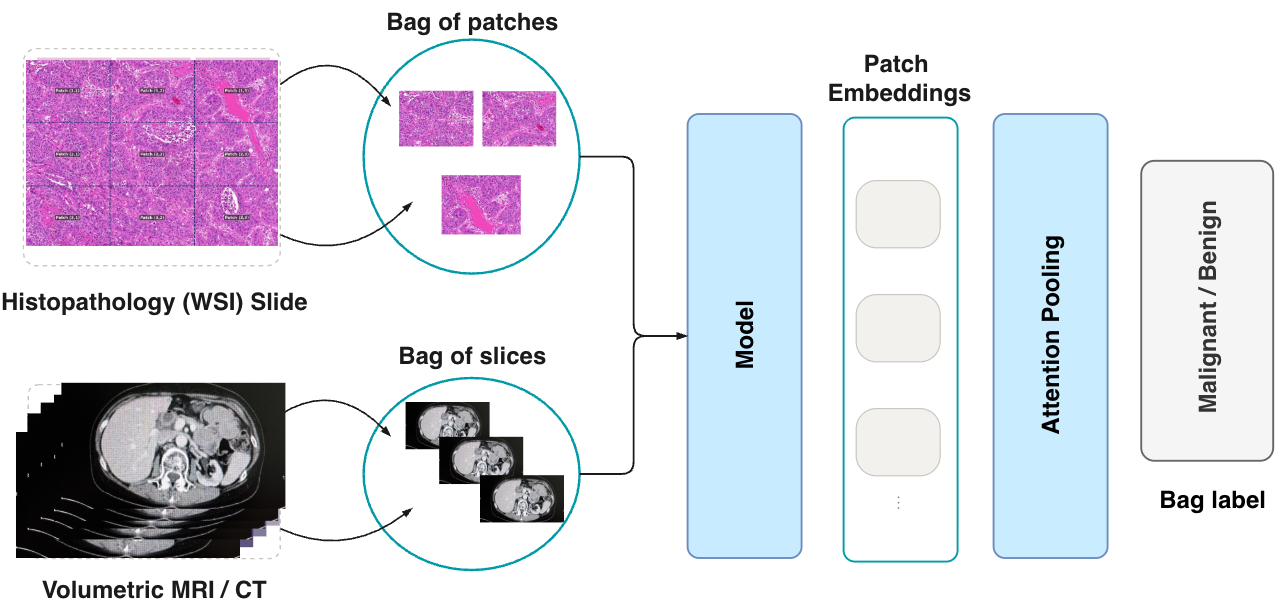}
    \caption{\textbf{Multi-instance learning (MIL)} predicts a bag-level label by aggregating information across image instances, extending conventional image-level classification. Instances may be non-overlapping patches from a whole-slide image or axial slices from a volumetric scan. Each instance is processed by a vision encoder, and the resulting representations are aggregated through a pooling layer---attention pooling~\cite{zhu2023provable} in our case---before classification. This setting captures cases in which diagnostic evidence is localized within a large acquisition without instance-level annotations.}
    \label{fig:mil-train}
\end{figure}

\begin{table}[htbp]
\centering
\small
\setlength{\tabcolsep}{6pt}
\caption{Segmentation performance (Aggregate Dice Score) on BRISC2025\citep{fateh2026brisc}
(brain MRI) and BUSI\citep{aumente2025multi} (breast ultrasound).}
\label{tab:segmentation}
\begin{tabular}{clccc}
\toprule
\rowcolor{avgbg}
\# & \textbf{Model} & \textbf{BRISC2025} & \textbf{BUSI} & \textbf{Mean} \\
\midrule
1  & BioVFM       & \textbf{84.81} & 71.85 & \textbf{78.33} \\
2  & OmniRad      & 80.36 & \textbf{75.37} & 77.86 \\
3  & MRI-CORE     & 83.22 & 71.75 & 77.48 \\
4  & MedSigLIP    & 82.29 & 71.83 & 77.06 \\
\rowcolor{radeobg}
5  & RADEO        & 82.32 & 70.67 & 76.50 \\
6  & BioMedCLIP   & 79.83 & 71.07 & 75.45 \\
7  & EndoViT      & 79.57 & 70.87 & 75.22 \\
8  & OpenMidnight & 81.37 & 68.52 & 74.95 \\
9  & IN-ViT       & 76.93 & 70.62 & 73.77 \\
10 & RAD-DINO     & 79.22 & 68.05 & 73.63 \\
11 & PubMedCLIP   & 69.72 & 67.53 & 68.62 \\
\bottomrule
\end{tabular}
\end{table}
\end{appendices}

\begin{figure*}[p]
\centering
\setlength{\tabcolsep}{6pt}
\renewcommand{\arraystretch}{1.4}
\begin{tabular}{@{}m{0.60\textwidth} >{\raggedright\arraybackslash}m{0.32\textwidth}@{}}
\toprule
\rowcolor{avgbg}
\textbf{Input image and attention overlay} & \textbf{Explanation} \\
\midrule

\includegraphics[width=\linewidth]{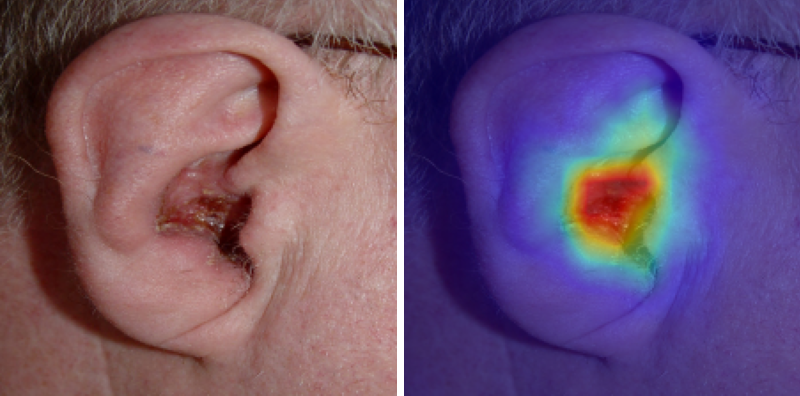} &
Image showing \textbf{keratosis pilaris} on the ear (from Fitzpatrick17k). \\

\includegraphics[width=\linewidth]{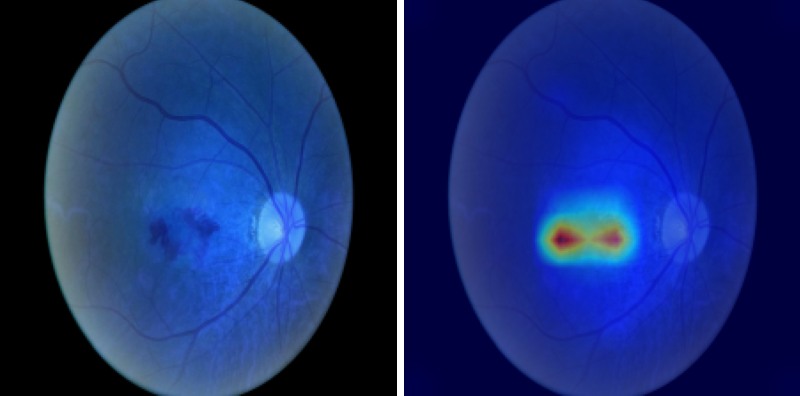} &
Image showing \textbf{age-related macular degeneration} also called AMD in the retina (from AOD). \\

\includegraphics[width=\linewidth]{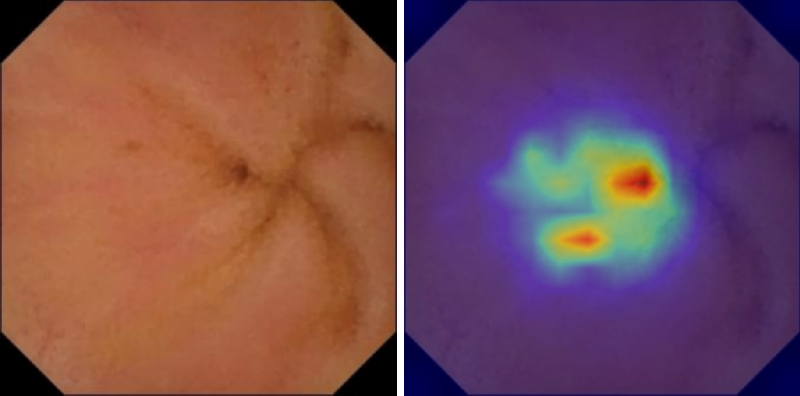} &
Image showing \textbf{erythema} in the gastrointestinal mucosa (from Kvasir-Capsule). \\

\includegraphics[width=\linewidth]{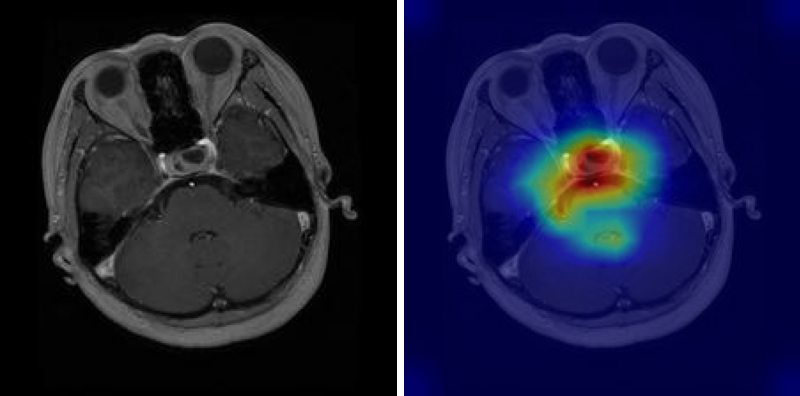} &
Image showing a \textbf{pituitary tumour} in the brain on axial T1 (from BRISC2025). \\

\bottomrule
\end{tabular}
\caption{Attention overlay examples produced by RADEO's transformer backbone. Each row shows an illustrative input image with its corresponding attention
overlay (left) and the dataset \textbf{label} for that image (right).}
\label{fig:attn-maps}
\end{figure*}

\end{document}